\documentclass{vail}
\usepackage[utf8]{inputenc}
\usepackage[T1]{fontenc}
\usepackage{hyperref}
\usepackage{url}
\usepackage{booktabs}
\usepackage{amsfonts}
\usepackage{microtype}
\usepackage{graphicx}
\usepackage{amssymb}
\usepackage{adjustbox}
\usepackage{colortbl}
\usepackage{array}
\usepackage{multirow}
\usepackage{makecell}
\usepackage{tikz}
\usepackage[most]{tcolorbox}
\usepackage{pifont}
\usepackage{enumitem}
\usepackage{caption}
\usepackage{subcaption}
\usepackage{float}
\usepackage{amsmath}
\usepackage{tabularx}
\usepackage[capitalize]{cleveref}
\usepackage{xspace}
\usepackage[normalem]{ulem}
\usepackage{tocloft}
\usepackage[sort]{natbib}
\setcitestyle{authoryear,round,citesep={,},aysep={,}}

\usepackage{titlesec}
\titlespacing*{\paragraph}
    {0pt}     
    {0.25em}  
    {1em}     

\newcommand{\ours}{DUET}

\definecolor{duetrow}{RGB}{217,217,255}

\newcommand{\huggingface}{\raisebox{-1.5pt}{\includegraphics[height=1.05em]{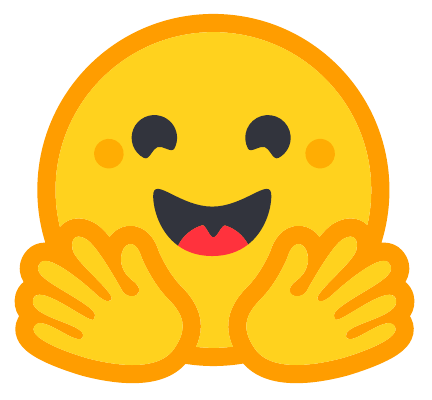}}\xspace}
\newcommand{\github}{\raisebox{-1.5pt}{\includegraphics[height=1.05em]{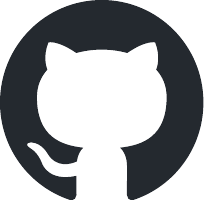}}\xspace}
\newcommand{\worldwideweb}{\raisebox{-1.5pt}{\includegraphics[height=1.05em]{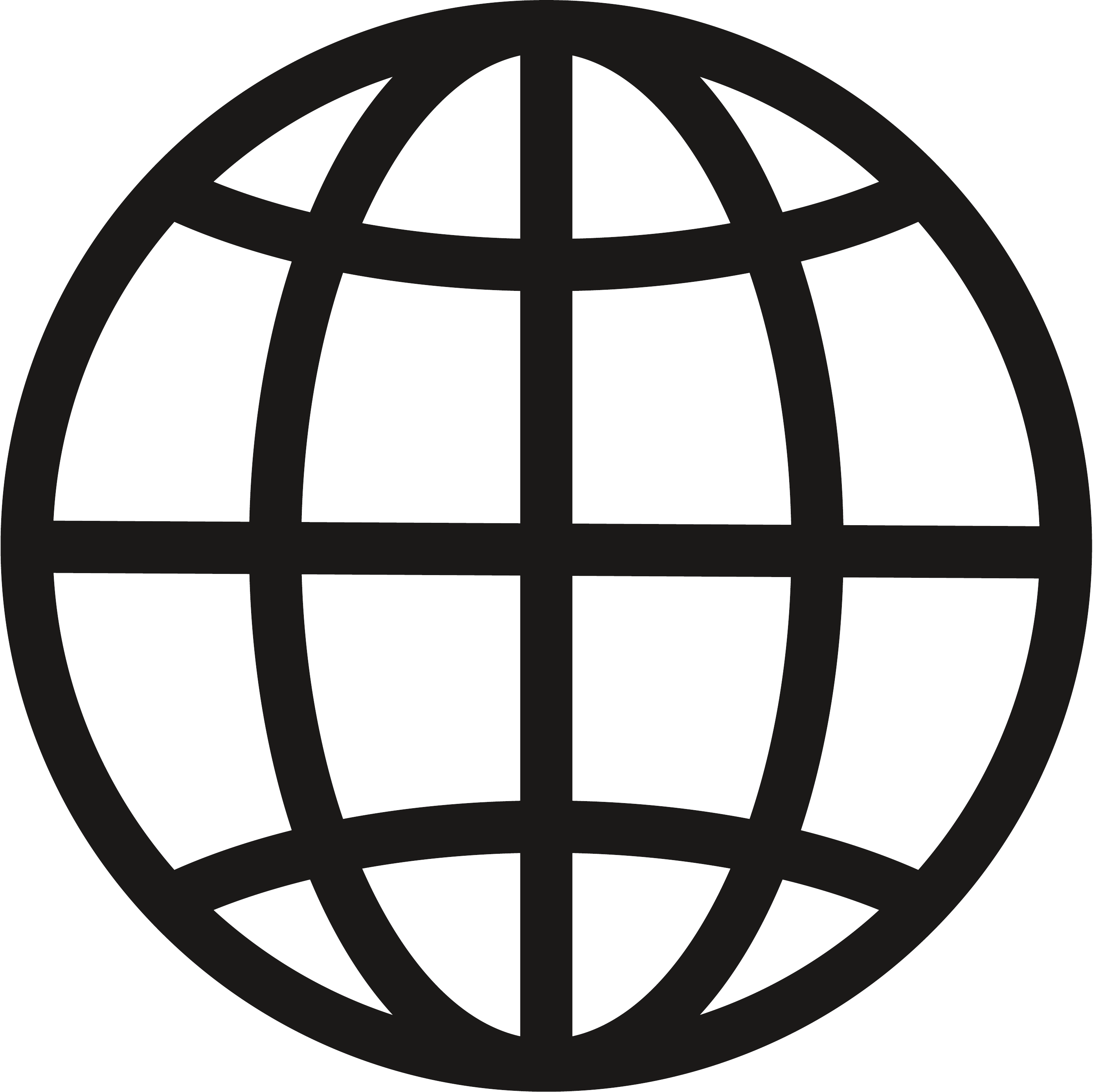}}\xspace}

\definecolor{scholarblue}{rgb}{0.21,0.49,0.74}
\definecolor{bluelink}{RGB}{0,113,188}
\definecolor{greenlink}{RGB}{0,188,113}
\hypersetup{
    colorlinks=true,%
    citecolor=scholarblue,%
    filecolor=red,%
    linkcolor=red!93!black,%
    urlcolor=bluelink
}

\newcommand{\finding}[2]{
    \begin{tcolorbox}[
        colback=white!90!gray,
        colframe=teal!60!black,
        arc=5pt,
        boxsep=5pt,
        left=10pt,
        right=10pt,
        top=2pt,
        bottom=2pt,
        boxrule=0.8pt,
        drop shadow=gray!50!white,
        enhanced jigsaw
    ]
    #2
    \end{tcolorbox}
}

\definecolor{navyblue}{HTML}{0071BC}
\iftrue   
\newcommand{\displaytodo}[1]{#1}
\else
\newcommand{\displaytodo}[1]{}
\fi

\def\eg{\emph{e.g.}}
\def\ie{\emph{i.e.}}

\makeatletter
\newcommand{\culine}[2]{%
    \def\temp@uline{\bgroup\markoverwith
        {\textcolor{#1}{\rule[-0.5ex]{2pt}{1pt}}}\ULon}%
    \temp@uline{#2}%
}
\newcommand{\cthickuline}[3][0.8pt]{%
    \def\temp@uline{\bgroup\markoverwith
        {\textcolor{#2}{\rule[-0.5ex]{2pt}{#1}}}\ULon}%
    \temp@uline{#3}%
}
\makeatother

\theoremstyle{plain}
\newtheorem{theorem}{Theorem}[section]

\newtheorem{lemma}[theorem]{Lemma}

\theoremstyle{definition}

\newtheorem{assumption}[theorem]{Assumption}
\crefname{assumption}{assumption}{assumptions}
\Crefname{assumption}{Assumption}{Assumptions}
\theoremstyle{remark}

\definecolor{sgpurple}{HTML}{7952A0}

\title{{\centering Discrete Weight Updates for Extreme Low-Bit Training \\ without Master Weights\par}}
\runningtitle{Discrete Weight Updates for Extreme Low-Bit Training}

\makeatletter
\renewcommand{\abscontent}{
    \noindent
    \centerline{\fontsize{15pt}{14pt}\selectfont\textbf{Abstract}}\vspace{2ex}
    \parbox{\dimexpr\linewidth}{\absfont \theabstract}
}
\renewcommand{\maketitle}{\bgroup\setlength{\parindent}{0pt}
    \begin{flushleft}
        {\raggedright \titlefont \@title\par}%
        \vskip8pt
        {\raggedright \@author\par}
        \vskip4pt
    \end{flushleft}
    \egroup
    {\abscontent}
    \thispagestyle{firststyle}
}

\makeatother

\renewcommand\Affilfont{\normalfont\fontsize{11}{15}\selectfont\centering}
\author{
    Seung-gyeom~Kim, Sukmin~Yun$^{\dagger}$\\
    \rule{0pt}{17pt}{\bfseries\fontsize{13}{15}\selectfont Hanyang University}\\
    {\normalfont\fontsize{9}{11}\selectfont $^{\dagger}$ Corresponding author.}
}

\begin{abstract}
Memory consumption has become a major bottleneck for training and deploying large models.
Although models with binary and ternary weights can offer large memory savings at inference, their updates still rely on full-precision master weights for effective optimization.
Stochastic rounding enables training without these master weights by matching the target continuous update in expectation, but rounding variance at extreme low-bit precision can undermine the desired loss decrease.
In this paper, we introduce a scalable yet memory-efficient framework, coined Discrete Updates for Extreme Low-Bit Training (\ours{}), that enables effective optimization directly in binary and ternary weight spaces without full-precision master weights.
Specifically, \ours{} minimizes the expected squared error between discrete and target continuous updates while matching only the target update magnitude in expectation. 
This constraint determines the expected number of discrete transitions, which is stochastically rounded to decide how many weights to update. 
Consequently, \ours{} can achieve more effective loss reduction by allocating these transitions to weights with the largest target update magnitudes.
We further compress the optimizer states guiding these transitions while maintaining competitive training quality even over long training horizons.
Across extensive experiments on extreme low-bit models, \ours{} consistently outperforms ECO and remains competitive with the STE baseline, while its relative memory savings increase with model size, reaching an $8.8\times$ reduction in peak memory per GPU compared to STE in the 235B-scale fine-tuning setup.
\end{abstract}

\begin{document}

\maketitle

\begin{center}
    \renewcommand{\arraystretch}{1.25}
    \begin{tabular}{rll}
        \worldwideweb{} & \textbf{Website} & \url{https://hyu-vail.github.io/DUET}\\
        \github{} & \textbf{Code} & \url{https://github.com/HYU-VAIL/DUET}\\
        \huggingface{} & \textbf{\ours{} Models} & \url{https://huggingface.co/HYU-VAIL} \\
    \end{tabular}
\end{center}

\begingroup
    \centering
    \captionsetup{font=small,hypcap=false}
    \includegraphics[width=0.85\textwidth]{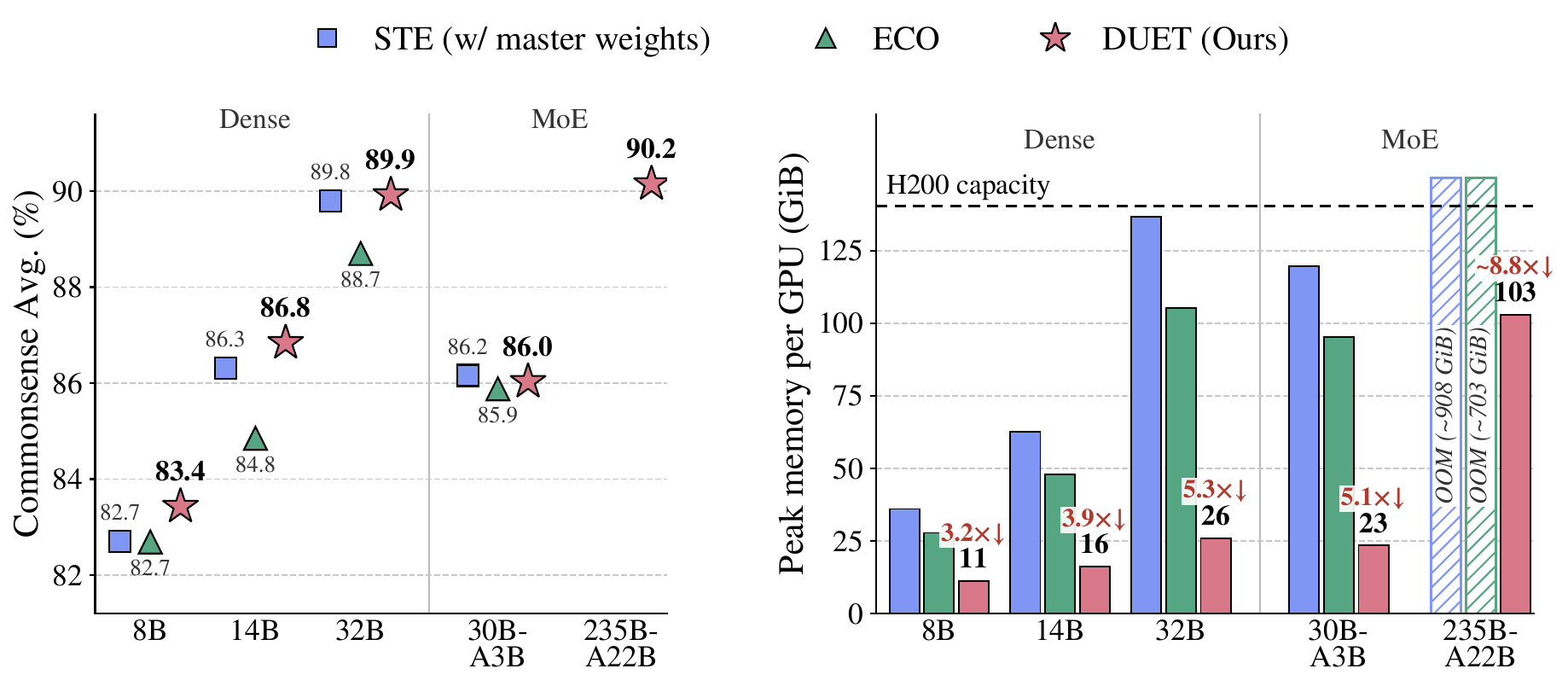}
    \captionof{figure}{\textbf{Performance of \ours{} and training memory reduction across model sizes.}
    \ours{} outperforms STE and ECO in accuracy on dense models and also remains competitive on MoE models. Its memory advantage grows with model scale, reaching an $8.8\times$ reduction at 235B. All models are quantized to ternary weights before fine-tuning.}
    \label{fig:main-teaser}
    \par
\endgroup

\newpage
{
    \hypersetup{linkcolor=black}
    \tableofcontents
}
\newpage
\section{Introduction}
\label{sec:intro}
Memory requirements remain a key obstacle to training and deploying large models, often determining the number of GPUs required.
Recent extreme low-bit models with binary or ternary weights reduce weight storage and memory bandwidth at inference, enabling cost-effective deployment~\citep{ma2024era, bonsai27b, tiionebitllms}.
However, such memory efficiency does not directly extend to training due to gradient computation and parameter updates.
In conventional training schemes for quantized models, \eg, quantization-aware training (QAT;~\citealp{jacob2018quantization}), a low-bit model is trained with full-precision master weights (\ie, latent weights), which are continuously updated through the straight-through estimator (STE;~\citealp{bengio2013estimating}) and quantized for the forward pass.
As a result, unlike their cost-effective inference, training costs almost as much as training full-precision models.

\noindent
Existing approaches reduce training memory by compressing optimizer states~\citep{dettmers2022bit, shazeer2018adafactor}, reducing gradient storage~\citep{zhang2023adam}, or eliminating full-precision master weights~\citep{nikdan2026eco, zhao2025direct}.
Training without full-precision master weights has been demonstrated at 4 and 8 bits with stochastic rounding (SR;~\citealp{gupta2015deep}), which samples each coordinate independently to match the target continuous update in expectation.
However, extending this approach to extreme low-bit models (\eg, binary and ternary) remains challenging.
For example, even a small target continuous update can trigger a much larger discrete weight transition under SR, producing a large rounding error.
Such transitions can lead to a large expected squared error between discrete and target continuous updates, which equals the total rounding variance of SR (\Cref{fig:teaser-weight-mse}).
High rounding variance can increase the loss in expectation even when the target update would decrease it. 
This risk motivates us to investigate discrete update rules that reduce the expected squared error relative to the continuous target while remaining effective with compressed optimizer states.

\noindent
In this paper, we introduce \ours{} (\textbf{D}iscrete \textbf{U}pdates for \textbf{E}xtreme Low-Bit \textbf{T}raining), a scalable yet memory-efficient framework for directly training binary and ternary models without full-precision master weights.
Specifically, we match the total target update magnitude in expectation while minimizing the expected squared error between discrete and target continuous updates subject to this constraint.
Dividing the total target update magnitude by the magnitude of a single transition gives the expected transition count, which we stochastically round to obtain the number of weights to update.
We then use TopK selection to allocate these transitions to weights with the largest target update magnitudes, minimizing the squared error for that count.
This design yields an expected squared error no greater than that of SR.
Moreover, we reset the first moment after each weight transition to prevent accumulated signals from repeatedly driving updates.
Interestingly, the proposed weight selection can be robust to small quantization errors in the optimizer states, as it depends on the relative magnitudes of the target updates.
This allows us to compress the optimizer states and accumulate gradients directly without a separate full-size weight-gradient buffer, substantially reducing memory use during training.

\noindent
To demonstrate the effectiveness, scalability, and stability of \ours{}, we evaluate it on various ternary models across fine-tuning, ternary QAT, and pretraining from scratch.
The ternary models trained with \ours{} consistently outperform those trained with ECO~\citep{nikdan2026eco} and DQT~\citep{zhao2025direct}, two baselines that also train without full-precision master weights.
In ternary weight fine-tuning of Qwen3~\citep{yang2025qwen3} and QAT of Llama-3.2-1B~\citep{grattafiori2024llama}, our models are also competitive with those trained using STE (\Cref{tab:qwen3-adaptation,tab:qwen3-235b,tab:llama-ternary-qat}).
Notably, \ours{} remains robust to optimizer-state compression across both fine-tuning and QAT, while ECO degrades substantially. 
For example, in 10B-token ternary QAT, ECO loses 7.1~pp (49.7\%$\rightarrow$42.6\%), whereas \ours{} retains 52.0\% average accuracy.
To assess stability over long training horizons, we pretrain binary and ternary Llama models from 30M to 200M parameters and a ternary Gemma-1B~\citep{team2025gemma} model.
Across all configurations, training with \ours{} remains stable (\Cref{fig:gemma1b-loss}) and achieves lower final validation loss than with STE, ECO, or DQT (\Cref{tab:pretraining-scaling,tab:binary-pretraining-scaling,tab:gemma-pretraining}).
Finally, the reduction in training memory relative to STE increases as model size grows from 8B to 235B and reaches approximately \(8.8\times\) for Qwen3-235B-A22B, which we fully fine-tune on just four H200 GPUs with a measured peak memory usage of 102.9~GiB per GPU (\Cref{fig:main-teaser}).

\noindent
Overall, \ours{} extends the memory benefits of extreme low-bit models from inference to training by updating binary and ternary weights directly.
These savings could enable on-device model updates after deployment, such as when a robot encounters a new environment.
We also believe that \ours{} can help researchers with limited GPU resources experiment with larger models on their existing hardware.
\begin{figure*}[t]
    \centering
    \includegraphics[width=0.997\textwidth]{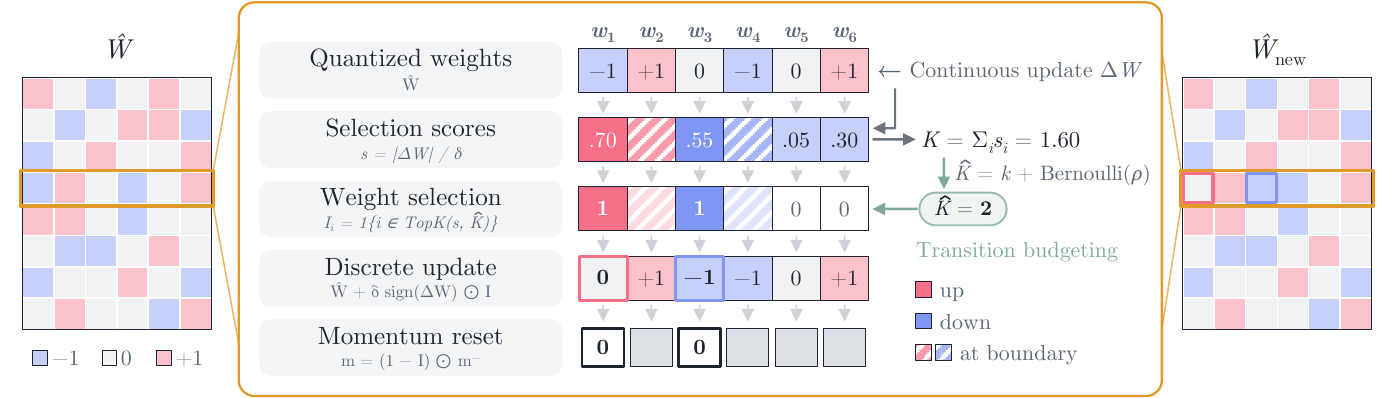}
    \caption{\textbf{Overview of \ours{}. }
    For each output channel, we stochastically round the sum of normalized update magnitudes over eligible weights to determine the number of transitions, excluding outward moves at the quantization boundaries.
    We then move the TopK weights to adjacent quantization levels in their target update directions and reset their first moments to zero.
    }
    \label{fig:duet-overview}
\end{figure*}

\section{Motivation}
\label{sec:motivation}

\subsection{Preliminaries}
\label{sec:setup}

\noindent\textbf{Quantization.}
Quantization-aware training (QAT) updates full-precision master weights while using quantized weights in the forward pass.
Let $W\in\mathbb R^n$ denote a group of weights with a shared quantization grid $\delta\mathcal C$, where $\delta>0$ is the spacing between adjacent quantization levels.
Its quantized representation is
\begin{equation}
    \hat W=Q(W)=\delta q,
    \qquad q=\mathcal Q_{\mathcal C}\left(\frac{W}{\delta}\right)
    \in\mathcal C^n,
    \qquad \delta=\frac{\alpha}{q_{\max}},
    \label{eq:quantized_forward}
\end{equation}
where $\mathcal Q_{\mathcal C}$ maps each element to the nearest code in $\mathcal C$, whose  adjacent codes differ by one, and $q_{\max}=\max_{c\in\mathcal C}|c|$.
Here, $\alpha>0$ denotes the maximum representable weight magnitude.
In this work, we focus on binary and ternary quantization with a quantization range of $[-\alpha,\alpha]$.\footnote{Ternary uses $\mathcal C=\left\{-1,0,+1\right\}$ with $\delta=\alpha$, while binary is equivalently represented by $\mathcal C=\left\{-\tfrac12,+\tfrac12\right\}$ with $\delta=2\alpha$.}
We can compute $\alpha$ from the mean weight magnitude (AbsMean;~\citealp{ma2024era}) or learn it (LSQ;~\citealp{Esser2020LEARNED}).

\noindent
For fixed $\delta$, $Q$ has zero derivative almost everywhere and is non-differentiable at quantization thresholds.
The identity straight-through estimator (STE;~\citealp{bengio2013estimating}) substitutes $1$ for this derivative in the backward pass, yielding the following approximation to the loss gradient
\begin{equation}
    \frac{\partial \mathcal L}{\partial w_i}
    =
    \frac{\partial \mathcal L}{\partial \hat w_i}
    \frac{\partial Q(w_i)}{\partial w_i}
    \overset{\mathrm{STE}}{\approx}
    \frac{\partial \mathcal L}{\partial \hat w_i}.
    \label{eq:ste_gradient}
\end{equation}
These surrogate gradients update full-precision master weights, which are requantized for each forward pass. Retaining these weights incurs memory overhead throughout training.

\noindent\textbf{Stochastic Rounding.}
Prior work~\citep{gupta2015deep, nikdan2026eco, zhao2025direct} directly trains quantized weights using SR, without full-precision master weights.
SR samples a discrete update $\Delta\hat W$ that matches the target continuous update $\Delta W$ (\eg, from SGD, Adam, or SGDM) in expectation.
To be specific, for updates satisfying $0<|\Delta w_i|\leq\delta$ and $\hat w_i+\Delta w_i$ within the quantization range, SR independently samples a transition for each eligible coordinate according to the following Bernoulli rule:
\begin{equation}
    \Delta\hat w_i
    =\delta\operatorname{sign}(\Delta w_i)I_i,
    \quad
    I_i\sim\operatorname{Bernoulli}(p_i),
    \quad
    p_i=\frac{|\Delta w_i|}{\delta}.
    \label{eq:sr-transition}
\end{equation}
The quantized weights are updated as $\hat W_{\mathrm{new}}=\hat W+\Delta\hat W$, thereby preserving the target continuous optimizer update at each coordinate in expectation over the random transition decisions: $\mathbb E_{\mathrm{SR}}[\Delta\hat w_i]=\Delta w_i$.

\vspace{-5pt}
\subsection{Observations}
\label{sec:method-motivation}
\vspace{-5pt}
We first examine the effect of rounding variance on loss descent at extreme low-bit precision.
To this end, we consider $n$ coordinates whose target continuous updates satisfy $0<|\Delta w_i|\le\delta$ and keep $\hat w_i+\Delta w_i$ within the quantization range, while holding all other weights fixed.

\begin{figure}[t]
    \centering
    \captionsetup[sub]{font=bf,justification=centering,singlelinecheck=false}
    \begin{subfigure}[b]{0.49\textwidth}
        \centering
        \includegraphics[height=0.70\linewidth,trim=17 12 10 7,clip]{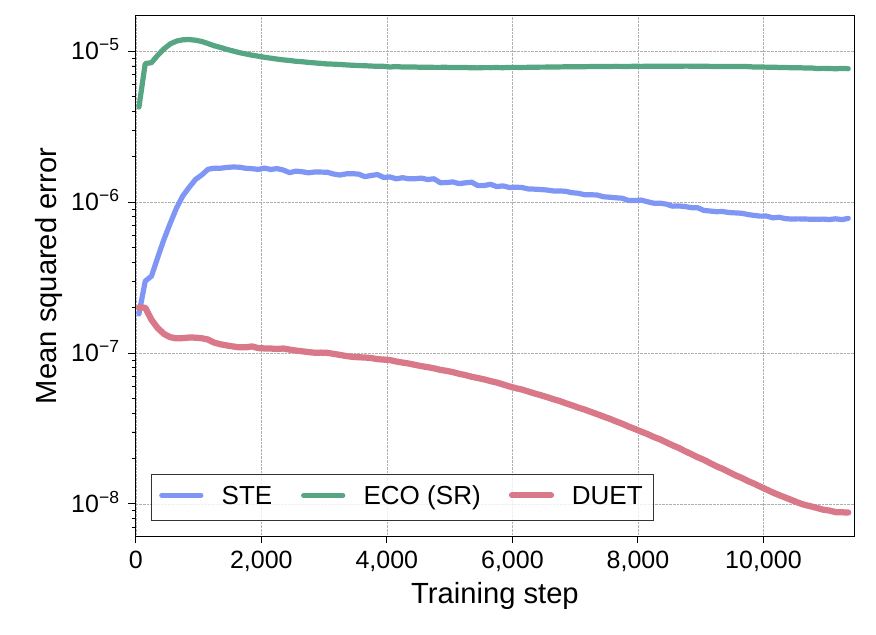}
        \caption{Mean squared error}
        \label{fig:teaser-weight-mse}
    \end{subfigure}
    \hfill
    \begin{subfigure}[b]{0.49\textwidth}
        \centering
        \includegraphics[height=0.70\linewidth,trim=24 12 10 7,clip]{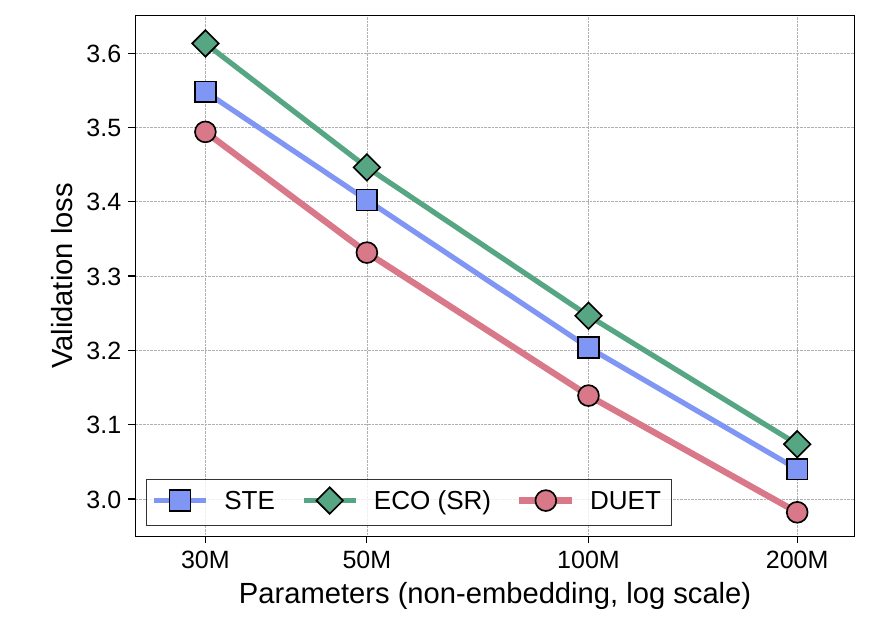}
        \caption{Validation loss across model sizes}
        \label{fig:teaser-scaling}
    \end{subfigure}
    \caption{\textbf{Mean squared error and ternary pretraining scaling.} 
    (a) Mean squared error between each method's discrete and target continuous updates, tracked throughout pretraining of a 30M-parameter ternary model.
    (b) Final C4 validation loss of ternary Llama models with 30M--200M non-embedding parameters, trained on $100N$ tokens using uncompressed optimizer states.
    }
    \label{fig:teaser}
\end{figure}

\noindent\textbf{Rounding Variance and Expected Loss.}
We observe errors between discrete and target continuous updates in SR approaches (\eg, ECO; \Cref{fig:teaser}).
With large quantization spacing, even small continuous updates can trigger much larger discrete transitions with low probability, causing deviations from the target updates.
We characterize this deviation using the expected squared error, which is equivalent to the total rounding variance for SR, as $\mathbb E_{\mathrm{SR}}[\Delta\hat W]=\Delta W$.
By \Cref{lem:sr-variance},
\begin{equation}
\mathbb E_{\mathrm{SR}}\!\left[\|\Delta\hat W-\Delta W\|_2^2\right]
=
\sum_{i=1}^{n}\operatorname{Var}_{\mathrm{SR}}(\Delta\hat w_i)
=
\sum_{i=1}^{n}\left(\delta|\Delta w_i|-(\Delta w_i)^2\right).
\label{eq:sr-variance}
\end{equation}
For fixed eligible updates, this error can increase linearly with the quantization spacing $\delta$.

\noindent
We also examine how rounding variance affects the expected loss after a discrete update.
Let $\epsilon=\Delta\hat W-\Delta W$ denote the rounding error.
Here, we consider a Taylor expansion around $\hat W+\Delta W$ with respect to $\epsilon$.
Since SR matches the target continuous update in expectation, $\mathbb E_{\mathrm{SR}}[\epsilon]=0$ and the first-order term vanishes in expectation.
Under the second-order approximation and assuming nonnegative Hessian diagonal entries $H_{ii}\geq0$, \Cref{lem:sr-expected-loss} gives the expected loss gap between SR and the target continuous update:
\begin{equation}
    \mathbb E_{\mathrm{SR}}[\mathcal L(\hat W+\Delta\hat W)]
    -\mathcal L(\hat W+\Delta W)
    \approx\frac{1}{2}\sum_{i=1}^{n}
    H_{ii}\operatorname{Var}_{\mathrm{SR}}(\Delta\hat w_i),
    \quad \Delta\hat W=\Delta W+\epsilon.
    \label{eq:sr-expected-loss}
\end{equation}
For a fixed eligible target continuous update, this variance penalty is non-decreasing in $\delta$.
Consequently, the expected loss after an SR update can be higher than $\mathcal L(\hat W)$ if the penalty exceeds the loss reduction from the target update.

\finding{1}{At extreme low-bit precision, the variance induced by SR can outweigh the loss reduction from the target continuous update, leading to an increase in expected loss.}
\section{Method}
\label{sec:method}

In this section, we introduce \ours{} (\textbf{D}iscrete \textbf{U}pdates for \textbf{E}xtreme Low-Bit \textbf{T}raining), a scalable yet memory-efficient framework that enables effective optimization directly in binary and ternary weight spaces without full-precision master weights (see \Cref{fig:duet-overview}).
In \Cref{sec:method-allocation}, we describe the transition budget and weight selection for discrete updates.
In \Cref{sec:memory-compression}, we present its memory-efficient implementation.
In \Cref{sec:analysis}, we analyze the expected squared update error and expected loss.

\subsection{Optimal Transition Allocation}
\label{sec:method-allocation}
In this section, we formulate weight selection as a constrained minimization of the expected squared error between discrete and target continuous updates.
The transition budget determines the number of weights to update by matching the target update magnitude in expectation, while weight selection prioritizes those with the largest target update magnitudes.
Momentum reset is applied after each transition.

\noindent\textbf{Number of Transitions.}
For each output channel (\ie, a row of the weight matrix), we match the total magnitude of the target update in expectation, as measured by the $\ell_1$ norm.
Let $\Delta W$ denote the target continuous update of the $n$ eligible weights (\Cref{sec:method-motivation}) with uniform quantization spacing $\delta$.
The SR transition probabilities (\Cref{eq:sr-transition}) serve as selection scores $\mathbf{s}=|\Delta W|/\delta$.
We define the transition budget $K$ as the expected number of discrete transitions, given by the sum of these scores
\begin{equation}
    K = \sum_{i=1}^{n}s_i
    = \frac{\|\Delta W\|_1}{\delta}.
    \label{eq:duet-transition-budget}
\end{equation}
To preserve this expectation with an integer transition count, we use stochastic rounding as follows
\begin{equation}
    \hat K = k + \operatorname{Bernoulli}(\rho),
    \quad \text{where } k = \lfloor K\rfloor
    \text{ and } \rho = K-k.
    \label{eq:duet-transition-count}
\end{equation}
This sampling rule ensures $\mathbb E[\hat K]=K$.
Each selected weight moves by $\delta$ in the direction of its target continuous update, giving $\|\Delta\hat W\|_1=\delta \hat K$.
Hence, the discrete update matches the total magnitude of the target update in expectation, satisfying $\mathbb E[\|\Delta\hat W\|_1]=\delta K=\|\Delta W\|_1$.
The transition count also has variance $\rho(1-\rho)\leq 1/4$, regardless of the number of eligible weights within the output channel.

\noindent\textbf{Weight Selection.}
Given the sampled transition count $\hat K$, let $I_i\in\{0,1\}$ indicate whether weight $i$ is selected, with marginal selection probability $p_i=\mathbb E_{\mathrm{DUET}}[I_i]$.
Since $\sum_{i=1}^{n}I_i=\hat K$ and $\mathbb E_{\mathrm{DUET}}[\hat K]=K$, we have $\sum_{i=1}^{n}p_i=K$.
We formulate weight selection as the constrained optimization problem
\begin{equation}
    \min_p\ \mathbb E_{\mathrm{DUET}}\|\Delta\hat W-\Delta W\|_2^2
    \quad\text{s.t.}\quad
    \sum_{i=1}^{n}p_i=K,\quad 0\le p_i\le1.
    \label{eq:duet-objective}
\end{equation}
Here, $\mathbb E_{\mathrm{DUET}}$ denotes the expectation over transition selection in \ours{}, with marginal probabilities $p$ as the optimization variables.
Selected weights move by $\delta$ in the directions of their target updates.
The expected squared error can be written as
\begin{equation}
    \mathbb E_{\mathrm{DUET}}\|\Delta\hat W-\Delta W\|_2^2
    =\delta^2K+\|\Delta W\|_2^2
    -2\delta\sum_{i=1}^{n}|\Delta w_i|p_i.
    \label{eq:duet-update-error}
\end{equation}
We provide the derivation in \Cref{app:update-error-derivation}.
For a fixed target update and transition budget, the first two terms are constant, so minimizing $\mathbb E_{\mathrm{DUET}}\|\Delta\hat W-\Delta W\|_2^2$ is equivalent to maximizing $\sum_{i=1}^{n}|\Delta w_i|p_i$.
An optimal allocation therefore prioritizes weights with the largest target update magnitudes.
We implement this allocation using TopK with the sampled count $\hat K$, breaking ties in a fixed order:
\begin{equation}
    I_i=\mathbf 1\{i\in\operatorname{TopK}(\mathbf{s},\hat K)\},
    \qquad
    \Delta\hat w_i=\delta\operatorname{sign}(\Delta w_i)I_i.
    \label{eq:duet-topk}
\end{equation}
This rule always selects the top $k$ weights and selects the next highest-scoring weight with probability $\rho$.
\Cref{sec:analysis} shows that this allocation achieves an expected squared error no greater than that of SR.
The quantized weights are then updated by applying the selected discrete transitions as follows\footnotemark 
\begin{equation}
    \hat W_{\mathrm{new}}=\hat W+\Delta\hat W
    =\hat W+\delta\operatorname{sign}(\Delta W)
    \odot I.
    \label{eq:duet-weight-update}
\end{equation}
\footnotetext{$\odot$ denotes element-wise multiplication.}
Each selected weight moves to an adjacent quantization level. Unselected weights remain unchanged.

\noindent\textbf{Momentum Reset.}
We empirically observe that ternary weights tend to concentrate at $-1$ and $+1$ without momentum reset (\Cref{fig:code-distribution}).
The first moment retains gradient information from before a transition and can continue to push the weight in the same direction.
Thus, we reset each selected weight's first moment immediately after its transition to remove the accumulated gradient information, setting
\begin{equation}
    m=(1-I)\odot m^-,
    \label{eq:duet-momentum-reset}
\end{equation}
where $m^-$ denotes the first moment before resetting and $I$ is defined in \Cref{eq:duet-topk}.
Updated weights accumulate momentum from subsequent gradients.
The reset leaves unselected first-moment entries unchanged before requantization and preserves the second moments and bias-correction counter.

\subsection{Memory Compression}
\label{sec:memory-compression}
We further reduce training memory by compressing optimizer states~\citep{dettmers2022bit, shazeer2018adafactor} and accumulating gradients directly into them~\citep{zhang2023adam}.
This avoids storing a separate full weight-gradient matrix in addition to the optimizer states.

\noindent\textbf{Optimizer-State Compression.}
We quantize the first moment $m$ to block-32 MXINT8 using stochastic rounding, building on 8-bit optimizer states~\citep{dettmers2022bit}.
Specifically, each block stores 32 8-bit values and one shared 8-bit scale, requiring 8.25 bits per weight.
We represent the second moment using FP32 row and column statistics, following Adafactor~\citep{shazeer2018adafactor}.
These statistics require $32/O+32/D$ bits per weight for an $O\times D$ matrix, where $O$ and $D$ denote the output and input dimensions.

\noindent
We reconstruct the moment estimates to compute the target continuous update $\Delta W$, from which we obtain the transition budget $K$ and selection mask $I$.
After applying the discrete update $\Delta\hat W$, we reset the selected entries of $m^-$ and requantize the resulting $m$ to MXINT8 (\Cref{eq:duet-momentum-reset}).
Compression may change $\Delta W$, but the TopK allocation still minimizes the expected squared error for this target update and its budget.
We evaluate the effect of optimizer-state compression on training quality in \Cref{tab:llama-ternary-qat}.

\noindent\textbf{Direct Gradient Accumulation.}
\label{sec:gradient-accumulation}
Following AdamA~\citep{zhang2023adam}, we accumulate gradient contributions directly into the optimizer states without storing a separate full weight-gradient matrix.
For $P$ data-parallel workers, let $g_t^{(p)}$ denote the gradient used for the discrete weight updates from worker $p$ at step $t$.
Define the average gradient $\bar g_t=P^{-1}\sum_{p=1}^{P}g_t^{(p)}$ and the average of the squared gradients $\overline{g_t^2}=P^{-1}\sum_{p=1}^{P}(g_t^{(p)})^2$, where squaring is performed element-wise.
Before transition selection, we update the first and second moments as
\begin{equation}
    m_t^-=\beta_1 m_{t-1}+(1-\beta_1)\bar g_t,
    \qquad
    v_t\approx\beta_2v_{t-1}+(1-\beta_2)\frac{1}{P}\overline{g_t^2}.
    \label{eq:direct-second-moment}
\end{equation}
The first-moment aggregation is exact before state quantization.
For the second moment, we approximate the squared average gradient $\bar g_t^2$ by omitting cross-worker products.
We use the same squared-gradient statistic to update the row and column factors of the second moment.
\subsection{Theoretical Analysis}
\label{sec:analysis}
We compare the expected squared error and expected loss of \ours{} and independent SR, with $\mathbb E_{\mathrm{DUET}}$ and $\mathbb E_{\mathrm{SR}}$ denoting expectations over their respective random transition decisions.
For eligible weights within an output channel, both methods use the same $\hat W$, $\Delta W$, and $\delta$ (\Cref{sec:method-allocation}).

\noindent\textbf{Expected Squared Error.}
We compare the expected squared errors of \ours{} and SR relative to $\Delta W$.
Let $p_i^{\mathrm{DUET}}=\mathbb E_{\mathrm{DUET}}[I_i]$ and $p_i^{\mathrm{SR}}=|\Delta w_i|/\delta$ denote the selection probabilities of \ours{} and SR.
Both satisfy $\sum_i p_i=K$ and $0\leq p_i\leq1$.
For fixed target update magnitudes $|\Delta w_i|$, minimizing the expected squared error is equivalent to maximizing $\sum_i |\Delta w_i|p_i$ over allocations with the same expected number of transitions. 
Under this constraint, TopK maximizes this sum by prioritizing weights with larger $|\Delta w_i|$.
By \Cref{lem:duet-error-comparison},
\begin{equation}
    \mathbb E_{\mathrm{DUET}}\|\Delta\hat W-\Delta W\|_2^2
    -\mathbb E_{\mathrm{SR}}\|\Delta\hat W-\Delta W\|_2^2
    =-2\delta\sum_{i=1}^{n}|\Delta w_i|
    (p_i^{\mathrm{DUET}}-p_i^{\mathrm{SR}})
    \leq0.
    \label{eq:duet-error-comparison}
\end{equation}
Hence, \ours{} achieves no greater expected squared error than SR for the same target update and expected number of transitions by favoring weights with larger target update magnitudes.

\noindent\textbf{Expected Loss Comparison.}
We compare expected losses using the second-order Taylor approximation of the loss around $\hat W$, denoted by $\mathcal L$.
We consider a target continuous update $\Delta W=-\eta\nabla\mathcal L(\hat W)$ with $\eta>0$ and assume that the Hessian satisfies $H=\nabla^2\mathcal L(\hat W)=h\mathbf I_n$, where $h\geq0$ and $\mathbf I_n$ is the identity matrix.
Matching the expected number of transitions gives both methods the same expected second-order term, $h\delta\|\Delta W\|_1/2$.
These terms cancel in the comparison, and the remaining first-order difference equals the difference in the expected squared error divided by $2\eta$.
By \Cref{lem:duet-loss-comparison}, we obtain
\begin{equation}
    \mathbb E_{\mathrm{DUET}}[\mathcal L(\hat W+\Delta\hat W)]
    - \mathbb E_{\mathrm{SR}}[\mathcal L(\hat W+\Delta\hat W)]
    \mathrel{=}
    \frac{
        \mathbb E_{\mathrm{DUET}}\|\Delta\hat W-\Delta W\|_2^2
        - \mathbb E_{\mathrm{SR}}\|\Delta\hat W-\Delta W\|_2^2
    }{2\eta}
    \leq 0.
    \label{eq:duet-loss-comparison}
\end{equation}
Hence, under the second-order Taylor approximation with $H=h\mathbf I_n$, TopK selection achieves an expected loss no greater than that of SR while using the same expected number of transitions.
\begin{table*}[t]
\centering
\caption{\textbf{Comparisons on ternary Qwen3 dense and MoE models.}
We report zero-shot accuracy (\%) for the original and CAT-Q checkpoints, as well as after fine-tuning on Commonsense170K.
STE (LSQ) and ECO use FP32 optimizer states, while \ours{} uses compressed optimizer states.
All fine-tuned methods start from the corresponding CAT-Q checkpoint for each Qwen3 model size.
}
\label{tab:qwen3-adaptation}
\begingroup
\small
\setlength{\tabcolsep}{3pt}
\renewcommand{\arraystretch}{1.02}
\begin{tabularx}{\textwidth}{@{}>{\raggedright\arraybackslash}p{0.27\textwidth}*{9}{>{\raggedleft\arraybackslash}X}@{}}
\toprule
& \multicolumn{8}{c}{\textbf{Commonsense accuracy (\%)} $\uparrow$} & \\
\cmidrule(lr){2-9}
\textbf{Method / Model} & BoolQ & PIQA & SIQA & HelS & WinG & ARC-C & ARC-E & OBQA & \textbf{Avg.}$\uparrow$ \\
\midrule
\textbf{Qwen3-8B} & \textit{86.54} & \textit{77.42} & \textit{51.79} & \textit{74.92} & \textit{68.03} & \textit{56.57} & \textit{80.93} & \textit{41.80} & \textit{67.25} \\
\quad CAT-Q & \textit{81.01} & \textit{73.34} & \textit{45.65} & \textit{59.43} & \textit{65.75} & \textit{40.70} & \textit{69.53} & \textit{36.80} & \textit{59.03} \\
\cmidrule(lr){1-10}
\quad STE & 67.40 & 84.39 & 79.53 & 89.55 & 81.14 & 80.63 & \textbf{92.13} & 86.80 & 82.70 \\
\quad ECO & 67.89 & 84.98 & \textbf{80.25} & 89.08 & 81.69 & 79.27 & 91.37 & 87.00 & 82.69 \\
\rowcolor{duetrow}
\quad \textbf{\ours{}}  & \textbf{68.59} & \textbf{85.26} & 79.43 & \textbf{90.67} & \textbf{84.29} & \textbf{81.14} & 90.66 & \textbf{87.40} & \textbf{83.43} \\
\midrule
\textbf{Qwen3-14B} & \textit{89.42} & \textit{79.65} & \textit{52.25} & \textit{78.83} & \textit{73.16} & \textit{60.58} & \textit{82.83} & \textit{46.20} & \textit{70.36} \\
\quad CAT-Q & \textit{84.68} & \textit{76.39} & \textit{48.06} & \textit{67.29} & \textit{68.27} & \textit{44.71} & \textit{72.73} & \textit{41.40} & \textit{62.94} \\
\cmidrule(lr){1-10}
\quad STE & 69.85 & 87.98 & \textbf{82.14} & \textbf{93.60} & 85.40 & \textbf{87.46} & \textbf{95.08} & 89.00 & 86.31 \\
\quad ECO & 68.59 & 86.62 & 80.86 & 92.15 & 84.37 & 85.15 & 93.69 & 87.40 & 84.85 \\
\rowcolor{duetrow}
\quad \textbf{\ours{}}  & \textbf{70.80} & \textbf{88.03} & 82.04 & 93.36 & \textbf{88.08} & 87.20 & 94.44 & \textbf{90.80} & \textbf{86.84} \\
\midrule
\textbf{Qwen3-32B} & \textit{86.30} & \textit{81.88} & \textit{52.46} & \textit{82.66} & \textit{73.56} & \textit{60.92} & \textit{83.12} & \textit{46.20} & \textit{70.89} \\
\quad CAT-Q & \textit{85.29} & \textit{78.24} & \textit{50.36} & \textit{74.32} & \textit{71.74} & \textit{53.92} & \textit{78.75} & \textit{44.60} & \textit{67.15} \\
\cmidrule(lr){1-10}
\quad STE & 73.21 & \textbf{91.89} & 83.21 & \textbf{95.72} & 89.98 & 91.81 & \textbf{97.39} & \textbf{95.20} & 89.80 \\
\quad ECO & 72.08 & 90.21 & 83.11 & 95.16 & 87.69 & 90.27 & 96.46 & 94.60 & 88.70 \\
\rowcolor{duetrow}
\quad \textbf{\ours{}}  & \textbf{74.98} & 91.13 & \textbf{83.47} & 95.63 & \textbf{91.24} & \textbf{91.98} & 97.31 & 93.60 & \textbf{89.92} \\
\midrule
\textbf{Qwen3-30B-A3B} & \textit{88.56} & \textit{80.14} & \textit{50.00} & \textit{77.66} & \textit{69.93} & \textit{56.23} & \textit{79.25} & \textit{45.00} & \textit{68.35} \\
\quad CAT-Q & \textit{79.17} & \textit{74.97} & \textit{44.17} & \textit{63.16} & \textit{63.85} & \textit{43.43} & \textit{67.38} & \textit{37.60} & \textit{59.22} \\
\cmidrule(lr){1-10}
\quad STE & 70.31 & \textbf{88.08} & \textbf{81.78} & \textbf{93.23} & 84.06 & \textbf{87.46} & \textbf{95.54} & 88.80 & \textbf{86.16} \\
\quad ECO & 70.03 & 87.65 & 81.68 & 91.83 & 85.00 & 86.86 & 94.19 & \textbf{89.80} & 85.88 \\
\rowcolor{duetrow}
\quad \textbf{\ours{}}  & \textbf{70.95} & 87.54 & 81.68 & 93.00 & \textbf{86.35} & 85.58 & 94.95 & 88.20 & 86.03 \\
\bottomrule
\end{tabularx}
\par\smallskip
\endgroup
\end{table*}

\section{Experiments}
\label{sec:experiments}
We demonstrate the effectiveness of \ours{} on ternary models from 1B up to 235B and consider two initialization settings:
(i) Qwen3~\citep{yang2025qwen3} models quantized to ternary with CAT-Q~\citep{wang2026catq} through post-training quantization (PTQ), and
(ii) the full-precision pretrained Llama-3.2-1B checkpoint~\citep{grattafiori2024llama} quantized to ternary before training.
In both, we directly update ternary weights without full-precision master weights and evaluate zero-shot commonsense reasoning.

\subsection{Setup}
\label{sec:experimental-setup}

\noindent\textbf{Training setup.}
We train all models on four H200 GPUs with activation checkpointing, using \ours{} to optimize ternary weights and AdamW~\citep{loshchilov2018decoupled} for continuous parameters.
With optimizer-state compression, we use MXINT8 first moments and factored second moments; otherwise, both moments are stored in full precision.
For commonsense reasoning, we fine-tune Qwen3 for one epoch using a sequence length of 256 and a global batch size of 128. We keep the input embeddings and output head frozen during fine-tuning.
For Llama-3.2-1B, we perform ternary QAT for 10B tokens with a sequence length of 1,024 and a global batch size of 256 sequences.
See \Cref{app:implementation-dataset-details} for details.

\noindent\textbf{Datasets and evaluation.}
We fine-tune Qwen3 on Commonsense170K~\citep{hu-etal-2023-llm} and use the English portion of Ultra-FineWeb~\citep{wang2025ultra} for ternary QAT of Llama-3.2-1B.
Evaluation covers eight commonsense reasoning benchmarks for Qwen3 and five for Llama-3.2-1B, reporting zero-shot accuracy per task and the average.
Dataset and benchmark details are provided in \Cref{app:datasets-evaluation}.

\noindent\textbf{Baselines.}
We compare \ours{} with two baseline groups:
(a) methods without full-precision master weights, including ECO~\citep{nikdan2026eco} for Qwen3 and ECO and DQT~\citep{zhao2025direct} for Llama-3.2-1B, and
(b) STE methods with full-precision master weights, using LSQ~\citep{Esser2020LEARNED} for Qwen3 and AbsMean~\citep{ma2024era} for Llama-3.2-1B.
See \Cref{app:baselines} for details.

\subsection{Ternary Fine-Tuning at Various Model Sizes up to 235B}

\label{sec:main-experiments}
First, we evaluate whether \ours{} can achieve competitive 
performance without full-precision master weights across various model sizes.
To this end, we fine-tune ternary Qwen3 models up to 235B parameters on Commonsense170K and evaluate eight zero-shot commonsense reasoning benchmarks.

\noindent
As summarized in \Cref{tab:qwen3-adaptation}, \ours{} significantly outperforms ECO, a baseline without full-precision master weights, improving average accuracy by 1.03~pp (86.56\% vs.\ 85.53\%).
In particular, average accuracy improves by 1.99~pp on Qwen3-14B (86.84\% vs.\ 84.85\%).
STE, which uses full-precision master weights, achieves 86.24\% average accuracy.
In contrast, \ours{} achieves 0.31~pp higher average accuracy without them.
These results indicate that direct ternary updates can maintain competitive fine-tuning accuracy across both dense and MoE models without full-precision master weights.
\begin{table*}[!t]
\centering
\caption{\textbf{Comparisons on ternary Qwen3-235B with optimizer-state compression.}
We report zero-shot accuracy (\%) before and after fine-tuning on Commonsense170K. Comp. denotes compressed optimizer states; OOM values indicate estimated memory requirements per GPU.
}
\label{tab:qwen3-235b}
\begingroup
\small
\setlength{\tabcolsep}{2pt}
\renewcommand{\arraystretch}{1.02}
\begin{tabularx}{\textwidth}{>{\raggedright\arraybackslash}p{0.23\textwidth}c*{9}{>{\raggedleft\arraybackslash}X}}
\toprule
& & \multicolumn{8}{c}{\textbf{Commonsense accuracy (\%)} $\uparrow$} & \\
\cmidrule(lr){3-10}
\textbf{Method / Model} & \textbf{Comp.} & BoolQ & PIQA & SIQA & HelS & WinG & \mbox{ARC-C} & \mbox{ARC-E} & OBQA & \textbf{Avg.}$\uparrow$ \\
\midrule
\textbf{Qwen3-235B-A22B} & -- & \textit{89.54} & \textit{82.92} & \textit{54.91} & \textit{85.87} & \textit{79.01} & \textit{65.27} & \textit{84.89} & \textit{45.00} & \textit{73.43} \\
\quad CAT-Q & -- & \textit{81.47} & \textit{79.16} & \textit{48.93} & \textit{74.12} & \textit{69.61} & \textit{47.70} & \textit{74.03} & \textit{41.40} & \textit{64.55} \\
\cmidrule(lr){1-11}
\quad STE & \textcolor{red}{$\times$} & \multicolumn{9}{c}{\textit{OOM} ($\sim$908~GiB/GPU)} \\
\quad ECO & \textcolor{red}{$\times$} & \multicolumn{9}{c}{\textit{OOM} ($\sim$703~GiB/GPU)} \\
\quad ECO & \textcolor{green!50!black}{$\checkmark$} & \textbf{74.74} & \textbf{92.38} & \textbf{83.21} & \textbf{96.34} & 90.13 & 91.30 & 96.84 & 94.00 & 89.87 \\
\rowcolor{duetrow}
\quad \textbf{\ours{}} & \textcolor{green!50!black}{$\checkmark$} & 73.43 & 92.17 & \textbf{83.21} & 95.91 & \textbf{91.95} & \textbf{92.49} & \textbf{97.05} & \textbf{95.00} & \textbf{90.15} \\
\bottomrule
\end{tabularx}
\endgroup
\end{table*}

\noindent
We next evaluate Qwen3-235B-A22B on four H200 GPUs to examine the scalability of \ours{}.
As shown in \Cref{tab:qwen3-235b}, optimizer-state compression allows both ECO and \ours{} to fine-tune the model on the four GPUs.
Specifically, \ours{} uses 102.9~GiB of peak memory per GPU, while STE and ECO with FP32 optimizer states are estimated to require 908 and 703~GiB per GPU, respectively.
These requirements are $8.8\times$ and $6.8\times$ higher than \ours{}'s measured peak memory.
With compressed optimizer states, \ours{} achieves 90.15\% average accuracy, compared with 89.87\% for ECO.

\noindent
As shown in \Cref{fig:main-teaser}, \ours{} maintains stable training across model sizes even with compressed optimizer states, while reducing peak training memory per GPU by $3.2\times$--$8.8\times$ relative to STE with FP32 optimizer states.
More detailed experiments on GPU memory savings and accuracy under optimizer-state compression are provided in \Cref{sec:memory-capacity}.
Overall, \ours{} maintains competitive accuracy while substantially reducing the memory required for ternary fine-tuning.

\begin{table*}[t]
\centering
\caption{\textbf{Ternary quantization-aware training of Llama-3.2-1B.}
We compare full-precision and compressed optimizer states after QAT on 10B tokens from the English subset of Ultra-FineWeb, starting from the pretrained checkpoint.
We report zero-shot commonsense accuracy (\%), with Avg.\ denoting the mean over five benchmarks.
MW indicates the use of full-precision master weights.
}
\label{tab:llama-ternary-qat}
\begingroup
\small
\setlength{\tabcolsep}{5pt}
\renewcommand{\arraystretch}{1.1}
\begin{tabularx}{\textwidth}{>{\raggedright\arraybackslash}Xc*{6}{r}}
\toprule
& & \multicolumn{6}{c}{\textbf{Commonsense accuracy (\%)} $\uparrow$} \\
\cmidrule(l){3-8}
\textbf{Method} & \textbf{MW} & \textbf{ARC-E} & \textbf{ARC-C} & \textbf{HellaSwag} & \textbf{PIQA} & \textbf{WinoGrande} & \textbf{Avg.} \\
\midrule
BF16 & \textcolor{green!50!black}{$\checkmark$} & 65.4 & 31.3 & 47.7 & 74.2 & 60.3 & 55.8 \\
STE & \textcolor{green!50!black}{$\checkmark$} & 66.3 & 30.4 & 39.5 & 72.0 & 55.2 & 52.7 \\
\midrule
\multicolumn{8}{l}{\textit{Full-precision optimizer states}} \\
DQT & \textcolor{red}{$\times$} & 48.4 & 17.6 & 27.5 & 61.2 & 51.8 & 41.3 \\
ECO & \textcolor{red}{$\times$} & 61.9 & 25.7 & 37.2 & 70.1 & 53.4 & 49.7 \\
\rowcolor{duetrow}
\textbf{\ours{}} & \textcolor{red}{$\times$} & \textbf{64.9} & \textbf{30.0} & \textbf{39.9} & \textbf{71.3} & \textbf{53.7} & \textbf{52.0} \\
\midrule
\multicolumn{8}{l}{\textit{Compressed optimizer states}} \\
DQT & \textcolor{red}{$\times$} & 49.8 & 18.1 & 27.5 & 61.3 & 49.8 & 41.3 \\
ECO & \textcolor{red}{$\times$} & 49.2 & 22.4 & 28.4 & 62.6 & 50.4 & 42.6 \\
\rowcolor{duetrow}
\textbf{\ours{}} & \textcolor{red}{$\times$} & \textbf{63.7} & \textbf{30.0} & \textbf{39.4} & \textbf{71.0} & \textbf{55.7} & \textbf{52.0} \\
\bottomrule
\end{tabularx}
\endgroup
\end{table*}

\vspace{-10pt}
\subsection{Ternary QAT of Pretrained LLMs}
\label{sec:llama-ternary-qat}
We investigate whether \ours{} can convert pretrained Llama-3.2-1B to ternary precision through QAT on 10B tokens without full-precision master weights.
The pretrained weights are directly rounded to ternary without additional PTQ calibration for methods without master weights.
To examine the effect of optimizer-state compression, we compare full-precision and compressed optimizer states for DQT, ECO, and \ours{} on five zero-shot commonsense reasoning benchmarks.
We also report STE results with pretrained full-precision weights as master weights.

\noindent
As shown in \Cref{tab:llama-ternary-qat}, \ours{} achieves 52.0\% average zero-shot accuracy with full-precision optimizer states, outperforming the SR-based baselines ECO (49.7\%) and DQT (41.3\%) by 2.3~pp and 10.7~pp.
In particular, the largest improvement over DQT is observed on ARC-E, where \ours{} improves accuracy by 16.5~pp (64.9\% vs.\ 48.4\%).
Despite direct ternary initialization without additional PTQ calibration, \ours{} also remains within 0.7~pp of STE, which achieves 52.7\% average accuracy.

\noindent
Notably, \ours{} maintains an average accuracy of 52.0\% after optimizer-state compression, whereas ECO's accuracy drops by 7.1~pp (49.7\% $\rightarrow$ 42.6\%), narrowing its advantage over DQT to 1.3~pp.
The larger degradation of ECO reflects its sensitivity to momentum precision, as low-precision quantization can distort the accumulated residual information required for subsequent error compensation.
In contrast, \ours{} is less sensitive to momentum precision, as it determines the transition count from the target update magnitude and selects weights based on their relative target update magnitudes.
Thus, small perturbations to the optimizer states can affect the discrete updates only if they alter transition allocation or update directions.
These results suggest that \ours{} enables effective ternary QAT with compressed optimizer states while maintaining competitive accuracy.

\finding{2}{\ours{} significantly outperforms ECO and remains competitive with STE in ternary fine-tuning and QAT, while it is robust to optimizer-state compression without full-precision master weights.}
\section{Ablation Study and Analysis}
\label{sec:ablation}

\begin{figure}[t]
    \centering
    \includegraphics[width=\textwidth]{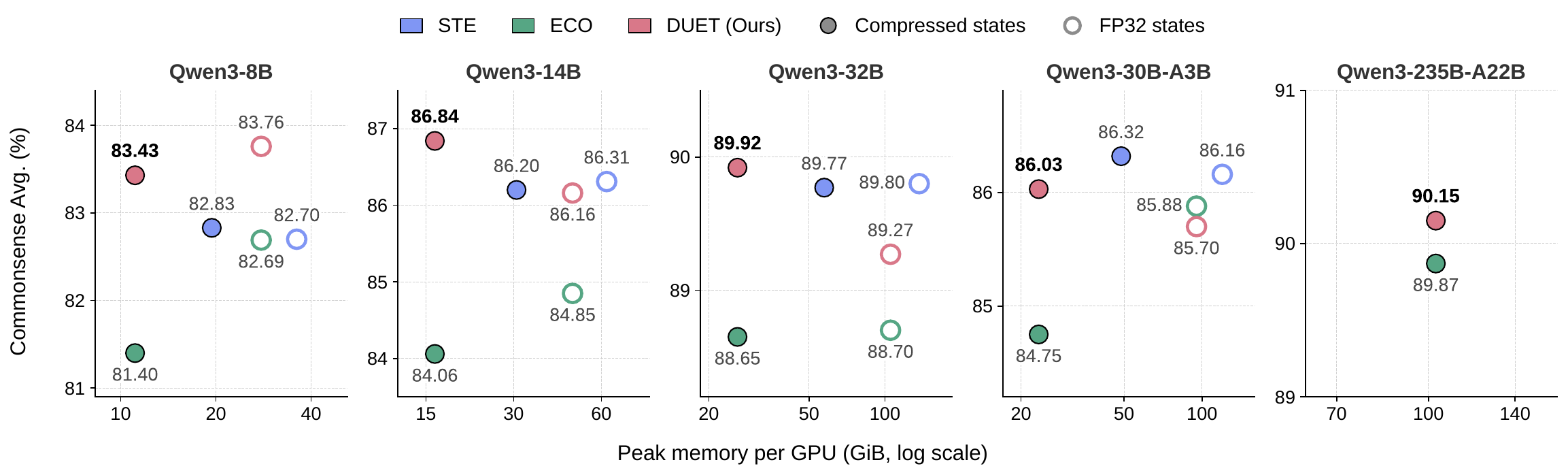}
    \caption{\textbf{Accuracy--memory trade-off in Qwen3 fine-tuning.}
    We compare average accuracy across eight commonsense benchmarks against peak memory per GPU (GiB) on four H200 GPUs.
    Filled and open markers denote compressed and FP32 optimizer states.
    Compression uses MXINT8 first moments, factored second moments, and direct gradient accumulation.
    With compressed states, \ours{} consistently outperforms ECO on all five models and enables fine-tuning of Qwen3-235B-A22B at 102.9~GiB per GPU.
    }
    \label{fig:accuracy-memory}
    \label{fig:acc-vs-mem}
\end{figure}

In this section, we evaluate three aspects of \ours{}.
First, we study pretraining of models with 30M to 1B parameters from random initialization (\Cref{tab:pretraining-scaling,tab:binary-pretraining-scaling,tab:gemma-pretraining}).
Second, we compare GPU memory usage and model capacity on four H200 GPUs (\Cref{fig:acc-vs-mem}).
Third, we examine how first-moment precision, TopK selection, and momentum reset affect training quality (\Cref{tab:moment-ablation,tab:transition-ablation}).
More ablations appear in \Cref{app:more-ablation}.

\begin{table*}[t]
\centering
\caption{\textbf{Scaling ternary pretraining from 30M to 200M parameters.}
We compare final C4 validation loss and perplexity (PPL) after training for $100N$ tokens, where $N$ is the non-embedding parameter count.
All methods use uncompressed optimizer states.
\ours{} achieves the lowest loss and PPL at every scale when training from random initialization without full-precision master weights.}
\label{tab:pretraining-scaling}
\begingroup
\small
\setlength{\tabcolsep}{4pt}
\begin{tabularx}{\textwidth}{@{}>{\raggedright\arraybackslash}p{0.29\textwidth}*{8}{>{\raggedleft\arraybackslash}X}@{}}
\toprule
\multirow{2}{*}{\textbf{Method}} & \multicolumn{2}{c}{\textbf{30M}} & \multicolumn{2}{c}{\textbf{50M}} & \multicolumn{2}{c}{\textbf{100M}} & \multicolumn{2}{c}{\textbf{200M}} \\
\cmidrule(lr){2-3}\cmidrule(lr){4-5}\cmidrule(lr){6-7}\cmidrule(l){8-9}
& \textbf{Loss}$\downarrow$ & \textbf{PPL}$\downarrow$ & \textbf{Loss}$\downarrow$ & \textbf{PPL}$\downarrow$ & \textbf{Loss}$\downarrow$ & \textbf{PPL}$\downarrow$ & \textbf{Loss}$\downarrow$ & \textbf{PPL}$\downarrow$ \\
\midrule
STE & 3.5479 & 34.74 & 3.4022 & 30.03 & 3.2038 & 24.63 & 3.0401 & 20.91 \\
DQT & 3.9986 & 54.52 & 3.9242 & 50.61 & 3.8067 & 45.00 & 3.7290 & 41.64 \\
ECO & 3.6129 & 37.07 & 3.4462 & 31.38 & 3.2465 & 25.70 & 3.0737 & 21.62 \\
\rowcolor{duetrow}
\textbf{\ours{}} & \textbf{3.4939} & \textbf{32.91} & \textbf{3.3315} & \textbf{27.98} & \textbf{3.1391} & \textbf{23.08} & \textbf{2.9821} & \textbf{19.73} \\
\bottomrule
\end{tabularx}
\endgroup
\end{table*}

\begin{table*}[t]
\centering
\caption{\textbf{Extending discrete updates to binary (1-bit) pretraining.}
We compare C4 validation loss and PPL under the same training setup as in \Cref{tab:pretraining-scaling}.
\ours{} achieves the lowest loss and PPL across all model sizes without maintaining full-precision master weights throughout the training.}
\label{tab:binary-pretraining-scaling}
\begingroup
\small
\setlength{\tabcolsep}{4pt}
\begin{tabularx}{\textwidth}{@{}>{\raggedright\arraybackslash}p{0.29\textwidth}*{8}{>{\raggedleft\arraybackslash}X}@{}}
\toprule
\multirow{2}{*}{\textbf{Method}} & \multicolumn{2}{c}{\textbf{30M}} & \multicolumn{2}{c}{\textbf{50M}} & \multicolumn{2}{c}{\textbf{100M}} & \multicolumn{2}{c}{\textbf{200M}} \\
\cmidrule(lr){2-3}\cmidrule(lr){4-5}\cmidrule(lr){6-7}\cmidrule(l){8-9}
& \textbf{Loss}$\downarrow$ & \textbf{PPL}$\downarrow$ & \textbf{Loss}$\downarrow$ & \textbf{PPL}$\downarrow$ & \textbf{Loss}$\downarrow$ & \textbf{PPL}$\downarrow$ & \textbf{Loss}$\downarrow$ & \textbf{PPL}$\downarrow$ \\
\midrule
STE & 3.6970 & 40.33 & 3.5399 & 34.46 & 3.3362 & 28.11 & 3.1596 & 23.56 \\
DQT & 4.2076 & 67.20 & 4.1207 & 61.60 & 4.0059 & 54.92 & 3.9300 & 50.90 \\
ECO & 3.7758 & 43.63 & 3.6011 & 36.64 & 3.3877 & 29.60 & 3.1934 & 24.37 \\
\rowcolor{duetrow}
\textbf{\ours{}} & \textbf{3.6024} & \textbf{36.69} & \textbf{3.4210} & \textbf{30.60} & \textbf{3.2282} & \textbf{25.24} & \textbf{3.0646} & \textbf{21.43} \\
\bottomrule
\end{tabularx}
\endgroup
\end{table*}

\begin{table*}[t]
\centering
\begin{minipage}[t]{\textwidth}
\centering
\captionsetup{justification=raggedright,singlelinecheck=false}
\caption{\textbf{Ternary Gemma-1B pretraining from scratch.}
Final training loss, validation loss, and validation perplexity (PPL) are measured after 20B C4 tokens with uncompressed optimizer states.
MW indicates full-precision master weights.
\ours{} achieves the lowest values on all three metrics.}
\label{tab:gemma-pretraining}
\begingroup
\small
\setlength{\tabcolsep}{2.5pt}
\begin{tabularx}{\linewidth}{@{}>{\raggedright\arraybackslash}X>{\centering\arraybackslash}X*{3}{>{\raggedleft\arraybackslash}X}@{}}
\toprule
\textbf{Method} & \textbf{MW} & \textbf{Train loss}$\downarrow$ & \textbf{Val. loss}$\downarrow$ & \textbf{PPL}$\downarrow$ \\
\midrule
STE & \textcolor{green!50!black}{$\checkmark$} & 3.042 & 3.028 & 20.66 \\
\midrule
DQT & \textcolor{red}{$\times$} & 3.660 & 3.640 & 38.11 \\
ECO & \textcolor{red}{$\times$} & 3.123 & 3.105 & 22.32 \\
\rowcolor{duetrow}
\textbf{\ours{}} & \textcolor{red}{$\times$} & \textbf{3.008} & \textbf{2.992} & \textbf{19.93} \\
\bottomrule
\end{tabularx}
\endgroup
\end{minipage}
\end{table*}

\begin{figure}[t]
    \centering
    \includegraphics[width=0.95\textwidth]{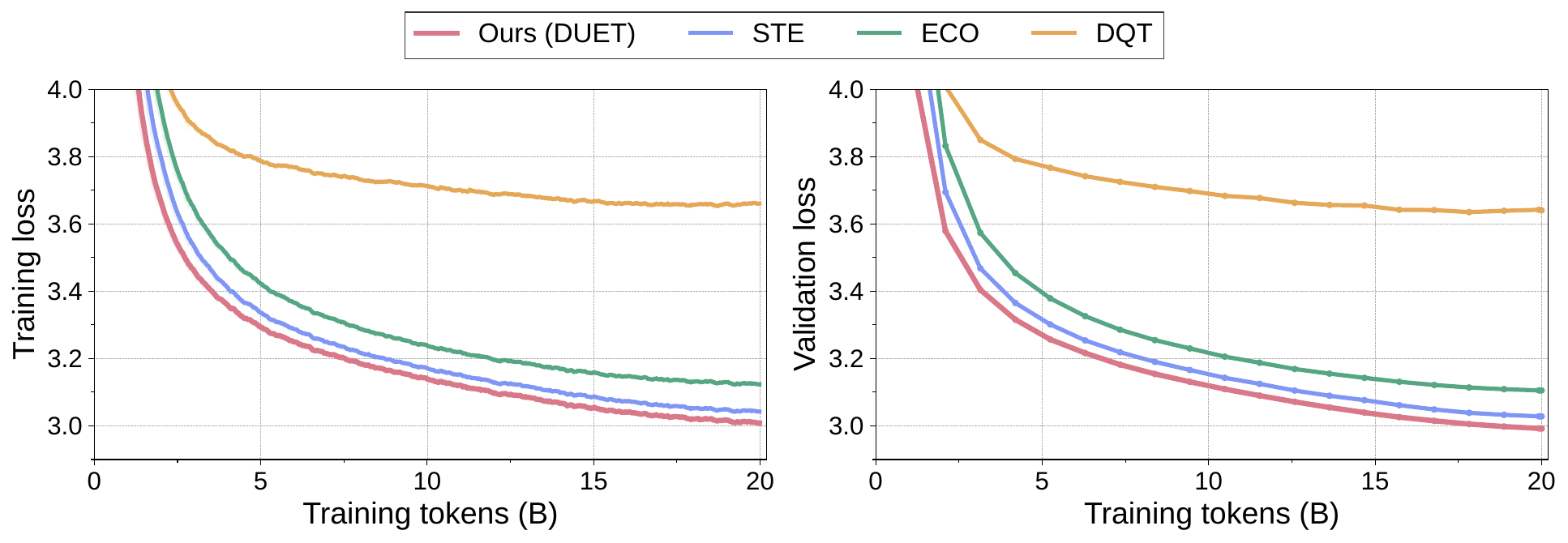}
    \caption{\textbf{Training stability of ternary Gemma-1B over 20B tokens.}
    We track training loss (left) and validation loss (right) during pretraining from random initialization on C4 with uncompressed optimizer states.
    \ours{} continues to reduce both losses throughout training, following a trajectory similar to STE with slightly lower final losses, while ECO remains higher and DQT approaches a plateau.}
    \label{fig:gemma1b-loss}
\end{figure}

\vspace{-5pt}
\subsection{Scaling and Stability of Low-Bit Pretraining}
\label{sec:long-horizon}
\vspace{-5pt}

We study whether \ours{} can train low-bit models from random initialization and remain stable during long-horizon training without full-precision master weights.
Following the training setup of ECO~\citep{nikdan2026eco}, we pretrain binary and ternary Llama models at four scales (30M--200M parameters) on C4 for $100N$ tokens each (3B--20B tokens), where $N$ denotes the non-embedding parameter count.
We further evaluate larger-scale training by pretraining ternary Gemma-1B~\citep{team2025gemma} from scratch on C4 for 20B tokens.
All experiments use uncompressed optimizer states. See \Cref{app:training-settings} for details.

\noindent\textbf{(i) Scaling ternary pretraining from 30M to 200M parameters.}
\Cref{tab:pretraining-scaling} reports the results across four model sizes.
\ours{} achieves significantly lower final validation loss and perplexity than ECO and DQT at every scale, while achieving slightly lower validation losses than STE despite training without full-precision master weights.
As shown in \Cref{fig:teaser-scaling}, the gap between \ours{} and STE remains favorable as the model size increases from 30M to 200M.

\noindent\textbf{(ii) Scaling binary pretraining from 30M to 200M parameters.}
We also evaluate \ours{} at binary (1-bit) precision in \Cref{tab:binary-pretraining-scaling}.
\ours{} consistently achieves the lowest final validation loss and perplexity across all four model sizes.
At 200M parameters, \ours{} reaches a validation loss of 3.0646 and a perplexity of 21.43, compared with 3.1596 and 23.56 for STE.
These results extend the effectiveness of our discrete updates from ternary to binary pretraining across model scales.

\noindent\textbf{(iii) Pretraining Gemma-1B for 20B tokens.}
We further test \ours{} on ternary Gemma-1B over 20B training tokens.
As reported in \Cref{tab:gemma-pretraining}, \ours{} achieves the lowest final training and validation losses of 3.008 and 2.992, respectively.
\Cref{fig:gemma1b-loss} shows that ECO remains above STE throughout training, while DQT improves only marginally in the later stages.
In contrast, \ours{} continues to reduce both losses in the later stages of training and finishes with lower losses than STE.
The continued improvement at 20B tokens shows that \ours{} remains effective for 1B-scale pretraining without full-precision master weights.

\noindent\textbf{(iv) Mean squared error comparison.}
We also measure the update error between each method's realized discrete update and its target continuous update during pretraining of a 30M-parameter ternary model.
As shown in \Cref{fig:teaser-weight-mse}, \ours{} achieves lower error than STE and ECO over most of training.
The larger errors arise from STE's quantized-weight oscillations around rounding thresholds~\citep{nagel2022overcoming} and ECO's rounding variance under SR (\Cref{eq:sr-variance}).
These results indicate that \ours{} reduces update error, producing discrete updates that closely approximate the target continuous updates.

\noindent
Overall, these results demonstrate that \ours{} enables stable pretraining of both binary and ternary models from random initialization without full-precision master weights across the evaluated settings.

\subsection{GPU Memory Efficiency}
\label{sec:memory-capacity}
We examine how removing full-precision master weights and compressing optimizer states reduce GPU memory usage while retaining fine-tuning accuracy.
We compare STE, ECO, and \ours{} with FP32 and compressed optimizer states on five Qwen3 models (8B--235B parameters), using four H200 GPUs as in \Cref{sec:experimental-setup}.
The FP32 configuration uses dense moments and a separate weight-gradient buffer, whereas the compressed configuration uses MXINT8 first moments, factored second moments, and direct gradient accumulation to eliminate this buffer. See \Cref{app:accuracy-memory} for details.

\noindent\textbf{(i) Memory savings and model size.}
As shown in \Cref{fig:acc-vs-mem}, optimizer-state compression and direct gradient accumulation reduce peak GPU memory for STE, ECO, and \ours{}.
To be specific, on Qwen3-32B, this configuration reduces STE's memory usage from 136.7 to 57.4~GiB per GPU, a $2.4\times$ reduction.
With the same configuration, \ours{} reduces memory from 105.2 to 26.0~GiB per GPU, a reduction of 75.3\%.
Combining compression with the removal of full-precision master weights thus yields a $5.3\times$ reduction relative to STE with FP32 optimizer states.
At 235B, directly updating ternary weights reduces weight storage to 13.2~GiB for \ours{}, enabling fine-tuning on four H200 GPUs. 
In contrast, STE requires 218.5~GiB per GPU for weight storage, including full-precision master weights, which alone exceeds the capacity of an H200 GPU and is 16.6$\times$ larger than that of \ours{} (\Cref{tab:memory-breakdown-4gpu}).

\begin{samepage}
\noindent\textbf{(ii) Accuracy under compression.}
We compare each method before and after optimizer-state compression under the training setup (\Cref{fig:accuracy-memory}).
\ours{} slightly improves average accuracy on three of the four models, while STE shows only small changes.
In contrast, ECO loses accuracy on all four models.
On Qwen3-8B, ECO's accuracy decreases by 1.29~pp (82.69\% to 81.40\%), compared with only 0.33~pp for \ours{} (83.76\% to 83.43\%).
ECO's sensitivity reflects its reliance on momentum to accumulate quantization errors, as reducing momentum precision weakens error compensation.
In contrast, our method exhibits greater robustness to optimizer-state compression by matching the total target update magnitude in expectation and allocating discrete transitions based on relative update magnitudes.

\noindent
These results demonstrate that \ours{} reduces GPU memory usage while retaining competitive fine-tuning accuracy across the evaluated model sizes.
\end{samepage}

\subsection{Component Ablations}
\label{sec:component-ablation}
\label{sec:optimizer-compression-ablation}
\begin{table*}[t]
\centering
\begin{minipage}[t]{0.48\textwidth}
\centering
\captionsetup{justification=raggedright,singlelinecheck=false}
\caption{\textbf{Ablation on optimizer-state compression.}
We vary moment precision and factorization on a 30M-parameter ternary model with TopK and momentum reset enabled.
Shading denotes the default compressed configuration used in the component ablations.}
\label{tab:moment-ablation}
\begingroup
\small
\renewcommand{\arraystretch}{1.15}
\setlength{\tabcolsep}{6pt}
\begin{tabularx}{\linewidth}{>{\centering\arraybackslash\hsize=1.2\hsize}X>{\centering\arraybackslash\hsize=1.2\hsize}X*{2}{>{\raggedleft\arraybackslash\hsize=0.8\hsize}X}}
\toprule
\textbf{First mom.} & \textbf{Factored $v$} & \textbf{Loss}\,$\downarrow$ & \textbf{PPL}\,$\downarrow$ \\
\midrule
FP32 & $\times$ & \textbf{3.4939} & \textbf{32.91} \\
MXINT8 & $\times$ & 3.5366 & 34.35 \\
MXINT4 & $\times$ & 4.0893 & 59.70 \\
\midrule
\rowcolor{duetrow}
MXINT8 & $\checkmark$ & 3.5176 & 33.70 \\
\bottomrule
\end{tabularx}
\endgroup

\end{minipage}\hfill
\begin{minipage}[t]{0.48\textwidth}
\centering
\captionsetup{justification=raggedright,singlelinecheck=false}
\caption{\textbf{Ablation on transition selection and momentum reset.}
We compare TopK with independent SR on a 30M-parameter ternary model with MXINT8 first moments and factored second moments. Momentum reset is ablated separately.
}
\label{tab:transition-ablation}
\begingroup
\small
\renewcommand{\arraystretch}{1.4375}
\setlength{\tabcolsep}{6pt}
\begin{tabularx}{\linewidth}{*{2}{>{\centering\arraybackslash}X}*{2}{>{\raggedleft\arraybackslash}X}}
\toprule
\textbf{TopK} & \textbf{Reset} & \textbf{Loss}\,$\downarrow$ & \textbf{PPL}\,$\downarrow$ \\
\midrule
$\times$ & $\checkmark$ & 3.7148 & 41.05 \\
$\checkmark$ & $\times$ & 3.6191 & 37.31 \\
\midrule
\rowcolor{duetrow}
$\checkmark$ & $\checkmark$ & \textbf{3.5176} & \textbf{33.70} \\
\bottomrule
\end{tabularx}
\endgroup

\end{minipage}
\end{table*}

Here, we use a 30M-parameter ternary model to study how first-moment precision, TopK selection, and momentum reset affect training quality.

\noindent\textbf{(i) Sensitivity to momentum precision.}
We vary first-moment precision while keeping the rest of the training setup fixed.
\Cref{tab:moment-ablation} shows that MXINT8 achieves similar performance to FP32, while MXINT4 substantially increases validation loss.
For example, with dense second moments, the loss increases only from 3.4939 to 3.5366 with MXINT8, but reaches 4.0893 with MXINT4.
Using MXINT8 first moments together with factored second moments achieves a loss of 3.5176, showing that substantial optimizer-state compression causes only a small increase in validation loss in this setting.

\noindent\textbf{(ii) Contributions of TopK selection and momentum reset.}
We next examine TopK selection and momentum reset using MXINT8 first moments and factored second moments.
Specifically, we compare TopK allocation with independent SR under the same expected transition budget and separately evaluate the effect of removing momentum reset.
\Cref{tab:transition-ablation} shows that both components improve training quality.
Replacing TopK with SR increases the validation loss from 3.5176 to 3.7148, while removing momentum reset increases it to 3.6191.
The larger loss increase with SR shows the importance of selecting weights with larger target update magnitudes.
Additional analyses of weight transitions and ternary weight distributions are provided in \Cref{sec:additional-analysis}.

\finding{3}{\ours{} enables stable pretraining from scratch of extreme low-bit models with 30M--1B parameters and substantially reduces training memory through optimizer-state compression.}
\section{Related Work}

\noindent\textbf{Extreme Low-Bit Large Language Models.}
Binary and ternary networks were originally studied in convolutional architectures~\citep{courbariaux2015binaryconnect, li2016ternary, zhu2017trained} and have recently been scaled to LLMs.
BitNet~\citep{wang2023bitnet}, BitNet b1.58~\citep{ma2024era, ma2025bitnet2b4t}, and subsequent open models~\citep{tiionebitllms, bonsai27b} demonstrate that large language models can be pretrained with binary or ternary weights.
Beyond pretraining from scratch, pretrained full-precision LLMs~\citep{yang2025qwen3, grattafiori2024llama} can be converted to ternary precision through post-training quantization (PTQ)~\citep{zhao2026twla, wang2026catq} or quantization-aware training (QAT)~\citep{chen2024ternaryllm, liu2025paretoq, huang2026tequila}.
TernaryLLM~\citep{chen2024ternaryllm} combines learnable quantization with knowledge distillation.
Learned Step Size Quantization (LSQ; \citealp{Esser2020LEARNED}) has also been explored in ternary LLM training~\citep{liu2025paretoq, huang2026tequila}, where quantization scales are jointly optimized with network weights, whereas BitNet b1.58~\citep{ma2024era} employs AbsMean quantization, computing the scale from the mean absolute value of the weights.
Although these quantization methods enable efficient low-bit inference, QAT typically relies on the straight-through estimator (STE; \citealp{bengio2013estimating}) and retains full-precision master weights~\citep{jacob2018quantization, li2016ternary}, limiting memory savings during training.
In contrast, our work reduces training memory by directly optimizing discrete weights without master weights, compressing optimizer states, and eliminating separate weight-gradient buffers.

\noindent\textbf{Training without Master Weights.}
Direct optimization of discrete weights has been explored as an alternative to maintaining full-precision master weights.
For binary networks, Bop~\citep{helwegen2019latent} flips weights using accumulated gradients, Bop2ndOrder~\citep{suarez2021bop} incorporates second-order statistics, and BOLD~\citep{nguyen2024boplusld} directly optimizes Boolean weights.
Stochastic rounding (SR;~\citealp{gupta2015deep}) preserves target continuous updates in expectation, with its optimization properties studied in quantized networks~\citep{li2017training, ozkara2025stochastic}.
More recently, DQT~\citep{zhao2025direct} directly trains ternary language models using SR, Q-GaLore~\citep{zhang2024qgalore} applies SR to INT8 weights, and ECO~\citep{nikdan2026eco} incorporates quantization errors into momentum for FP8 and INT4 training.
However, at extreme low-bit precision (\eg, binary and ternary), SR can map small continuous updates to much larger discrete transitions, causing large rounding variance.
In contrast, \ours{} selects weights with the largest target update magnitudes while matching the total target update magnitude in expectation, reducing the expected squared error.
\section{Conclusion}
\label{sec:conclusion}
In this work, we introduce \ours{}, a scalable yet memory-efficient framework for directly training binary and ternary models without full-precision master weights. 
\ours{} stochastically rounds the number of weight transitions to match the total target update magnitude in expectation and uses TopK to allocate the resulting transitions so as to minimize the expected squared error between the discrete update and its continuous target.
This transition rule also makes \ours{} less sensitive to momentum precision, allowing us to further reduce training memory by compressing the optimizer states while maintaining stable training.
In fine-tuning and ternary QAT, \ours{} achieves accuracy competitive with that of STE while outperforming the ECO baseline that also trains without full-precision master weights. 
In pretraining, it trains stably at scales up to 1B parameters and achieves lower final validation loss than STE, ECO, and DQT in both binary and ternary weight spaces. 
With compressed optimizer states and direct gradient accumulation, \ours{} achieves progressively larger reductions in peak training memory as model size grows from 8B to 235B. 
For Qwen3-235B-A22B, the reduction reaches approximately \(8.8\times\) relative to the estimated STE requirement with FP32 optimizer states, enabling full fine-tuning on just four H200 GPUs with a measured peak of 102.9~GiB per GPU.
We believe that reducing training memory could enable model updates on deployment devices and allow researchers with limited GPUs to train larger models.

\clearpage
\addcontentsline{toc}{section}{References}
\bibliography{references}
\bibliographystyle{plainnat}

\clearpage
\appendix
\section{Implementation \& Dataset Details}
\label{app:implementation-dataset-details}
We provide additional details on the optimizer implementation, training settings, datasets, evaluation protocols, and baselines used in the fine-tuning, QAT, and pretraining experiments.

\subsection{Optimization Details}
\label{app:optimization-details}

\noindent\textbf{Gradient clipping.}
Direct gradient accumulation processes gradients layer by layer during backpropagation, whereas global clipping requires the gradient norm across all layers.
We therefore use adaptive layer-wise clipping following AdaGC~\citep{wang2026adagc}, adopting its initialization procedure and hyperparameter settings.
Each layer's clipped gradient is accumulated directly into the optimizer states.

\noindent\textbf{Moment averaging and scheduling.}
We use large moment coefficients $\beta_1$ and $\beta_2$ to suppress transient gradient noise and stabilize discrete weight updates.
Our sensitivity study (\Cref{tab:sensitivity}) shows that reducing the adaptivity rates $1-\beta_i$ by a factor of 100 relative to the reference AdamW coefficients improves performance.
For training from scratch, we initialize
$1-\beta_{i,0}=(1-\beta_i^{\mathrm{ref}})/100$ for $i\in\{1,2\}$.
Following Bop2ndOrder~\citep{suarez2021bop}, we couple these rates to the learning-rate schedule:
\begin{equation}
1-\beta_{i,t}
=(1-\beta_{i,0})\max\{0.1,\min(r_t,1)\},
\label{eq:app-moment-schedule}
\end{equation}
where $t$ denotes the optimizer step and $r_t=1$ during warm-up and follows the normalized continuous-parameter learning rate during decay.
We use $1-\prod_{k=1}^{t}\beta_{i,k}$ for bias correction.
This schedule achieves lower validation loss than fixed moment coefficients on both 100M and 200M models.

\noindent\textbf{Scale optimization.}
We balance the relative updates of quantization scales and quantized weights (\Cref{eq:quantized_forward}), following LSQ's step-size gradient scaling~\citep{Esser2020LEARNED}. 
For a quantization group at step $t$, let $\alpha_t$ denote its scale, $\mathcal L_t$ the loss, and $G_t=\nabla_{\hat W_t}\mathcal L_t$ the gradient with respect to the quantized weights. 
The ratio $R_t=(|\nabla_{\alpha_t}\mathcal L_t|/\alpha_t)/(\|G_t\|_2/\|\hat W_t\|_2)$ measures their relative gradient magnitudes, with $R_t\approx1$ indicating balance. 
Since Adam's moment normalization largely cancels constant gradient rescaling, we instead adjust the scale learning rate.
We set
\begin{equation}
\eta_t^{\alpha}=\frac{\kappa}{\sqrt{N_g}}\eta_t^{\theta},
\qquad
\lambda_{\alpha}=\frac{\sqrt{N_g}}{\kappa}\lambda_{\theta},
\label{eq:app-scale-optimization}
\end{equation}
where $N_g$ is the quantization-group size, $\kappa$ is a multiplier, and $(\eta_t^{\theta},\lambda_{\theta})$ are the reference AdamW learning rate and weight decay for continuous parameters. 
This preserves the reference per-step weight decay for the group scales throughout the learning-rate schedule, because
$\eta_t^{\alpha}\lambda_{\alpha}=\eta_t^{\theta}\lambda_{\theta}$.

\subsection{Model Initialization}
\label{app:models-initialization}
We consider two checkpoint initialization settings for training with \ours{}.
PTQ-initialized models use CAT-Q~\citep{wang2026catq} ternary checkpoints of Qwen3~\citep{yang2025qwen3}, including the 8B, 14B, and 32B dense models and the 30B-A3B and 235B-A22B MoE models.
Qwen3 uses quantized transformer linear projections, while the output head and MoE routing parameters remain continuous.
We also initialize Llama-3.2-1B~\citep{grattafiori2024llama} from its full-precision pretrained checkpoint and quantize its weights to ternary before continuing training with discrete updates on the resulting quantized weights.

\vspace{-10pt}
\subsection{Training Settings}
\label{app:training-settings}

\noindent\textbf{Fine-tuning.}
We follow the SFT protocol of PiSSA~\citep{NEURIPS2024_db36f4d6} and TaRA~\citep{kim2026tara} for Qwen3, with the optimization settings in \Cref{tab:training-settings}.
For Qwen3, all transformer blocks are trainable, while the input embeddings and output head remain frozen.
We continue pretraining Llama-3.2-1B on the English subset of Ultra-FineWeb~\citep{wang2025ultra} for 10B tokens, following the ternary QAT setting of Tequila~\citep{huang2026tequila}.
All runs use four H200 GPUs, BF16 computation, and activation checkpointing.
Both model families use one scale per group of 128 input channels, optimized according to \Cref{eq:app-scale-optimization}.
For Qwen3, we optimize continuous parameters with AdamW~\citep{loshchilov2018decoupled} using $(\beta_1,\beta_2)=(0.9,0.999)$, $\epsilon=10^{-8}$, and zero weight decay.
For Qwen3 models, \ours{} uses fixed discrete-weight moment coefficients $(\beta_1,\beta_2)=(0.999,0.9999)$.
Qwen3 uses a warmup-stable-decay (WSD) learning-rate schedule, with cosine decay over the final 10\% of training steps.

\begin{table}[htbp]
\centering
\caption{\textbf{Training settings for Qwen3 fine-tuning and Llama-3.2-1B QAT.}
We report the settings used by \ours{} on Commonsense170K and Ultra-FineWeb.
LRs are peak values, with the continuous-parameter LR reported before scale normalization; batch sizes are global.
PTQ and WSD denote post-training quantization and warmup-stable-decay.}
\label{tab:training-settings}
\begingroup
\small
\setlength{\tabcolsep}{4pt}
\renewcommand{\arraystretch}{1.12}
\begin{tabularx}{\textwidth}{@{}>{\raggedright\arraybackslash}p{0.42\textwidth}*{2}{>{\centering\arraybackslash}X}@{}}
\toprule
\textbf{Setting} & \textbf{Qwen3} & \textbf{Llama-3.2-1B} \\
\midrule
Initialization & PTQ & Full precision \\
Weight format & Ternary & Ternary \\
Dataset & Commonsense170K & \makecell{Ultra-FineWeb\\(English)} \\
Training budget & 1 epoch & 10B tokens \\
Sequence length & 256 & 1,024 \\
Global batch (sequences) & 128 & 256 \\
Input embeddings / output head & Frozen & Trainable \\
\midrule
Discrete-weight LR & $2\times10^{-6}$ & $5\times10^{-5}$ \\
Continuous-parameter LR & $2\times10^{-6}$ & $10^{-3}$ \\
Quantization-group size $N_g$ & 128 & 128 \\
Scale multiplier $\kappa$ & 2 & 1 \\
LR schedule & WSD & Cosine \\
\bottomrule
\end{tabularx}
\par\smallskip
\endgroup
\end{table}

\noindent\textbf{Training from scratch.}
We train binary and ternary Llama models with 30M--200M non-embedding parameters and a ternary Gemma-1B model~\citep{team2025gemma} from scratch on C4~\citep{raffel2020exploring}, using a sequence length of 512 and uncompressed optimizer states.
Llama models use the T5 tokenizer, a global batch size of 512, and 3B, 5B, 10B, and 20B training tokens, respectively.
Gemma-1B uses its own tokenizer, a global batch size of 1,024, and 20B training tokens.
We adopt the model-specific learning rates and schedule of ECO~\citep{nikdan2026eco}.
The reference AdamW settings are $(\beta_1^{\mathrm{ref}},\beta_2^{\mathrm{ref}})=(0.9,0.98)$, $\epsilon=10^{-9}$, and a gradient clipping threshold of 1.0.
For discrete weights, we initialize $(\beta_{1,0},\beta_{2,0})=(0.999,0.9998)$ and follow \Cref{eq:app-moment-schedule}.
We set weight decay to 0.1 for embeddings and full-precision master weights (where present) and to zero for normalization parameters.
Quantization scales follow \Cref{eq:app-scale-optimization} with $N_g=128$ and $\lambda_{\alpha}=0.1\sqrt{N_g}/\kappa$, where $\kappa=2$ for 30M and 50M Llama models and $1$ otherwise.

\vspace{-5pt}
\subsection{Datasets and Evaluation}
\label{app:datasets-evaluation}

\noindent\textbf{Pretrained checkpoints and SFT.}
We evaluate Qwen3 checkpoints before and after SFT on eight commonsense benchmarks: BoolQ~\citep{clark2019boolq}, PIQA~\citep{bisk2020piqa}, Social IQA (SIQA)~\citep{sap2019social}, HellaSwag (HelS)~\citep{zellers2019hellaswag}, WinoGrande (WinG)~\citep{sakaguchi2021winogrande}, ARC-Challenge (ARC-C) and ARC-Easy (ARC-E)~\citep{clark2018think}, and OpenBookQA (OBQA)~\citep{mihaylov2018can} (\Cref{tab:qwen3-adaptation}).
SFT uses Commonsense170K~\citep{hu-etal-2023-llm}, with 120 examples held out for validation.
We score SFT models using task-specific answer extraction from generated responses.

\noindent\textbf{Ternary QAT.}
After ternary QAT, we evaluate Llama-3.2-1B on ARC-E, ARC-C, HellaSwag, PIQA, and WinoGrande (\Cref{tab:llama-ternary-qat}).
Both commonsense evaluation suites use per-task zero-shot accuracy.

\noindent\textbf{Pretraining from scratch.}
We report final C4~\citep{raffel2020exploring} validation loss and perplexity (PPL) for binary and ternary 30M--200M Llama models and ternary Gemma-1B (\Cref{tab:pretraining-scaling,tab:binary-pretraining-scaling,tab:gemma-pretraining}).
For Gemma-1B, we also report the final training loss and track both training and validation loss throughout pretraining.

\noindent\textbf{Training memory.}
The fine-tuning comparisons in \Cref{tab:memory-master-optimizer} report peak GPU memory in GiB per GPU on four H200 GPUs.
Requirements above device capacity are estimated and marked by $\sim$.

\vspace{-10pt}
\subsection{Baselines}
\label{app:baselines}
We compare \ours{} with STE, which retains full-precision master weights, and with ECO~\citep{nikdan2026eco} and DQT~\citep{zhao2025direct}, which train without full-precision master weights.
ECO and DQT use the same learning rates as \ours{}.
For baselines with full-precision master weights, we follow the learning-rate settings reported in the corresponding papers for each model and training setup.

\noindent\textbf{Fine-tuning.}
For Qwen3 SFT, we compare \ours{} with STE (LSQ) and ECO (\Cref{tab:qwen3-adaptation}).
All three methods start from the same CAT-Q checkpoint for each model.
We also evaluate the full-precision Qwen3 and CAT-Q checkpoints before fine-tuning.
STE learns quantization scales following LSQ~\citep{Esser2020LEARNED} and uses a learning rate of $10^{-4}$.
In \Cref{tab:qwen3-adaptation}, STE and ECO use FP32 optimizer states, while \ours{} uses compressed states.
We compare FP32 and compressed states for each method in \Cref{fig:accuracy-memory}.

\noindent\textbf{Ternary QAT.}
For Llama-3.2-1B, we compare \ours{} with STE using AbsMean ternarization~\citep{ma2024era}, ECO, and DQT (\Cref{tab:llama-ternary-qat}).
We train and evaluate STE, ECO, DQT, and \ours{} using the same 10B-token budget on the English subset of Ultra-FineWeb, starting from the pretrained checkpoint.

\noindent\textbf{Pretraining from scratch.}
We compare \ours{} with STE (AbsMean), ECO, and DQT on binary and ternary 30M--200M Llama models and ternary Gemma-1B (\Cref{tab:pretraining-scaling,tab:binary-pretraining-scaling,tab:gemma-pretraining}).
All baselines follow ECO's model-specific learning rates~\citep{nikdan2026eco}.

\noindent\textbf{Memory comparisons.}
We evaluate STE with FP32 optimizer states or the same compressed optimizer states and direct gradient accumulation as \ours{}.
All STE variants retain full-precision master weights.

\section{More Ablation Studies}
\label{app:more-ablation}

\subsection{Sensitivity Analysis}
\label{sec:baseline-precision-ablation}
We examine how weight precision, moment averaging, transition-budget granularity, and activation precision affect optimization and the choice of default settings.

\noindent\textbf{Extension to 2-bit weights.}
We test whether the proposed update rule extends to 2-bit weights using a 30M-parameter Llama model.
We extend \ours{} to 2-bit weights by expanding the quantization grid and applying transitions between adjacent levels.
\Cref{tab:bitwidth} compares \ours{} with STE, DQT, and ECO across 2-bit, ternary, and binary weights.
\ours{} achieves the lowest validation loss at all three precisions without full-precision master weights.
At 2 bits, its loss is 3.4617, compared with 3.4857 for STE and 3.5417 for ECO.
The gap over ECO grows from 0.080 at 2 bits to 0.119 at 1.58 bits and 0.173 at 1 bit.
Our transition allocation thus remains effective at 2-bit precision and provides larger gains at lower precision, as larger quantization spacing amplifies discrete-update mismatch.

\begin{table*}[htbp]
\centering
\begin{minipage}[t]{0.48\textwidth}
\captionsetup{justification=raggedright,singlelinecheck=false}
\caption{\textbf{Extension to 2-bit weights.}
Validation loss of a 30M-parameter model with 2-, 1.58-, or 1-bit weights.
The 1.58- and 1-bit columns repeat the 30M results in \Cref{tab:pretraining-scaling,tab:binary-pretraining-scaling}.
MW indicates full-precision master weights.}
\label{tab:bitwidth}
\end{minipage}\hfill
\begin{minipage}[t]{0.48\textwidth}
\captionsetup{justification=raggedright,singlelinecheck=false}
\caption{\textbf{Sensitivity to moment averaging.}
We divide the reference adaptivity rates $1-\beta_i$ by \texttt{div}, starting from $(\beta_1,\beta_2)=(0.9,0.98)$.
Larger divisors give longer averaging windows.
The default divisor of 100 yields the lowest validation loss across the evaluated averaging settings.}
\label{tab:sensitivity}
\end{minipage}
\par\nointerlineskip
\begin{minipage}[t]{0.48\textwidth}
\centering
\begingroup
\small
\setlength{\tabcolsep}{2.5pt}
\begin{tabularx}{\linewidth}{@{}>{\raggedright\arraybackslash}Xc*{3}{r}@{}}
\toprule
\multirow{2}{*}{\textbf{Update rule}} & \multirow{2}{*}{\textbf{MW}} & \multicolumn{3}{c}{\textbf{Weight bits}} \\
\cmidrule(l){3-5}
& & \textbf{2} & \textbf{1.58} & \textbf{1} \\
\midrule
STE & \textcolor{green!50!black}{$\checkmark$} & 3.4857 & 3.5479 & 3.6970 \\
DQT & \textcolor{red}{$\times$} & 3.8763 & 3.9986 & 4.2076 \\
ECO & \textcolor{red}{$\times$} & 3.5417 & 3.6129 & 3.7758 \\
\rowcolor{duetrow}
\textbf{\ours{}} & \textcolor{red}{$\times$} & \textbf{3.4617} & \textbf{3.4939} & \textbf{3.6024} \\
\bottomrule
\end{tabularx}
\endgroup

\end{minipage}\hfill
\begin{minipage}[t]{0.48\textwidth}
\centering
\begingroup
\small
\setlength{\tabcolsep}{2.5pt}
\begin{tabularx}{\linewidth}{@{}l>{\raggedright\arraybackslash}Xr@{}}
\toprule
\multirow{2}{*}{\textbf{\texttt{div}}} & \multirow{2}{*}{$(\beta_1,\beta_2)$} & \multirow{2}{*}{\textbf{Val. loss}$\downarrow$} \\
\noalign{\vskip\aboverulesep\vskip\cmidrulewidth\vskip\belowrulesep}
& & \\
\midrule
$1$ & $(0.9,0.98)$ & 3.6966 \\
$10$ & $(0.99,0.998)$ & 3.4846 \\
\rowcolor{duetrow}
$\mathbf{100}$ \textcolor{black!65}{(default)} & $\mathbf{(0.999,0.9998)}$ & \textbf{3.3315} \\
$1000$ & $(0.9999,0.99998)$ & 3.3606 \\
\bottomrule
\end{tabularx}
\endgroup

\end{minipage}
\end{table*}

\begin{table*}[!htbp]
\centering
\begin{minipage}[t]{0.48\textwidth}
\captionsetup{justification=raggedright,singlelinecheck=false}
\caption{\textbf{Ablation on transition-budget granularity.}
We vary the allocation unit on a 30M-parameter ternary model.
For a matrix with $O$ output and $D$ input channels, budgets span a row, 128 input channels, or the full tensor.}
\label{tab:budget-granularity}
\end{minipage}\hfill
\begin{minipage}[t]{0.48\textwidth}
\captionsetup{justification=raggedright,singlelinecheck=false}
\caption{\textbf{Comparisons across activation precisions.}
We compare validation loss on a 30M-parameter ternary model using 16-, 8-, and 4-bit activations (A16/A8/A4) and per-token absmax quantization of block-linear inputs.}
\label{tab:activation-quant}
\end{minipage}
\par\nointerlineskip
\begin{minipage}[t]{0.48\textwidth}
\centering
\begingroup
\small
\setlength{\tabcolsep}{4pt}
\begin{tabularx}{\linewidth}{@{}>{\raggedright\arraybackslash}Xlr@{}}
\toprule
\multirow{2}{*}{\textbf{Budget unit}} & \multirow{2}{*}{\textbf{Size}} & \multirow{2}{*}{\textbf{Val. loss}$\downarrow$} \\
\noalign{\vskip\aboverulesep\vskip\cmidrulewidth\vskip\belowrulesep}
& & \\
\midrule
\rowcolor{duetrow}
\textbf{Row} \textcolor{black!65}{(default)} & $D$ & \textbf{3.4939} \\
Group & 128 & 3.5072 \\
Tensor & $O\times D$ & 3.5070 \\
\bottomrule
\end{tabularx}
\endgroup

\end{minipage}\hfill
\begin{minipage}[t]{0.48\textwidth}
\centering
\begingroup
\small
\setlength{\tabcolsep}{2.5pt}
\makeatletter
\newcommand{\activationrowstrut}{\vrule width 0pt height 1.5\ht\@arstrutbox depth 1.5\dp\@arstrutbox}
\makeatother
\begin{tabularx}{\linewidth}{@{}>{\raggedright\arraybackslash}X*{3}{r}@{}}
\toprule
\multirow{2}{*}{\textbf{Method}} & \multicolumn{3}{c}{\textbf{Val. loss}$\downarrow$} \\
\cmidrule(l){2-4}
& \textbf{A16} & \textbf{A8} & \textbf{A4} \\
\midrule
\activationrowstrut STE & 3.5479 & 3.5558 & \textbf{3.7197} \\
\rowcolor{duetrow}
\activationrowstrut\textbf{\ours{}} & \textbf{3.4939} & \textbf{3.5231} & 3.7328 \\
\bottomrule
\end{tabularx}
\endgroup

\end{minipage}
\end{table*}

\noindent\textbf{Moment coefficients.}
We examine how moment coefficients affect training quality.
On a 50M-parameter model, we divide the reference values of $1-\beta_i$ by $\texttt{div}\in\{1,10,100,1000\}$, starting from $(\beta_1,\beta_2)=(0.9,0.98)$.
As shown in \Cref{tab:sensitivity}, validation loss decreases from 3.6966 to 3.3315 as $\texttt{div}$ increases from 1 to 100.
Increasing $\texttt{div}$ to 1000 raises the loss to 3.3606, showing that longer averaging does not always improve training quality.
Larger moment coefficients can reduce gradient noise and help TopK more reliably select weights with larger target update magnitudes, while excessively large coefficients can slow adaptation to recent gradients.
These results support our default choice of $\texttt{div}=100$.

\noindent\textbf{Transition budget allocation.}
We investigate whether transition budgets should follow the granularity of group-wise quantization scales.
Keeping the scale granularity fixed, we compare row-, group-, and tensor-wise budgets on a 30M-parameter ternary model.
As shown in \Cref{tab:budget-granularity}, row-wise allocation achieves a validation loss of 3.4939, compared with 3.5072 for group-wise and 3.5070 for tensor-wise allocation.
Group-wise budgets restrict transition allocation within each group, while a tensor-wise budget makes different output channels compete for transitions.
Summing transition scores across each row allows TopK to prioritize weights across quantization groups without competition between output channels.
The observed advantage is consistent with this allocation flexibility, supporting our default choice of one budget per output channel.

\noindent\textbf{Activation precision.}
We assess whether direct ternary weight updates remain effective with low-bit activations. 
We compare \ours{} with STE at 16-, 8-, and 4-bit activation precision (A16, A8, and A4) on a 30M-parameter ternary model, using the same per-token absmax quantizer for block-linear inputs. 
As shown in \Cref{tab:activation-quant}, \ours{} achieves lower validation loss at A16 and A8, but slightly higher loss at A4 (3.7328 vs.\ 3.7197). 
Lower-precision activation values at A4 can introduce noise into gradient estimates, making the choice of weights for discrete updates less reliable.
Our update rule remains competitive with STE at A4, although the advantage observed at A16 and A8 is no longer maintained.

\begin{figure}[H]
\centering
\captionsetup[subfigure]{font=small,justification=centering}
\begin{subfigure}[b]{0.45\linewidth}
    \input{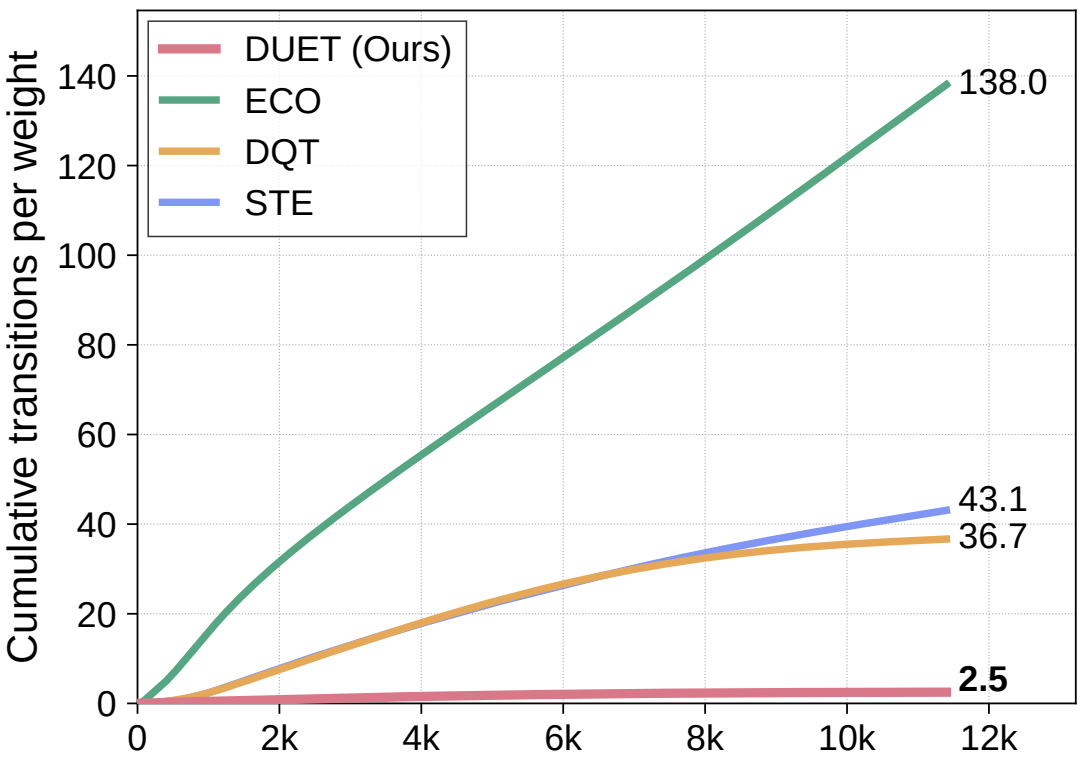}
\end{subfigure}
\hspace{0.04\linewidth}%
\begin{subfigure}[b]{0.45\linewidth}
    \input{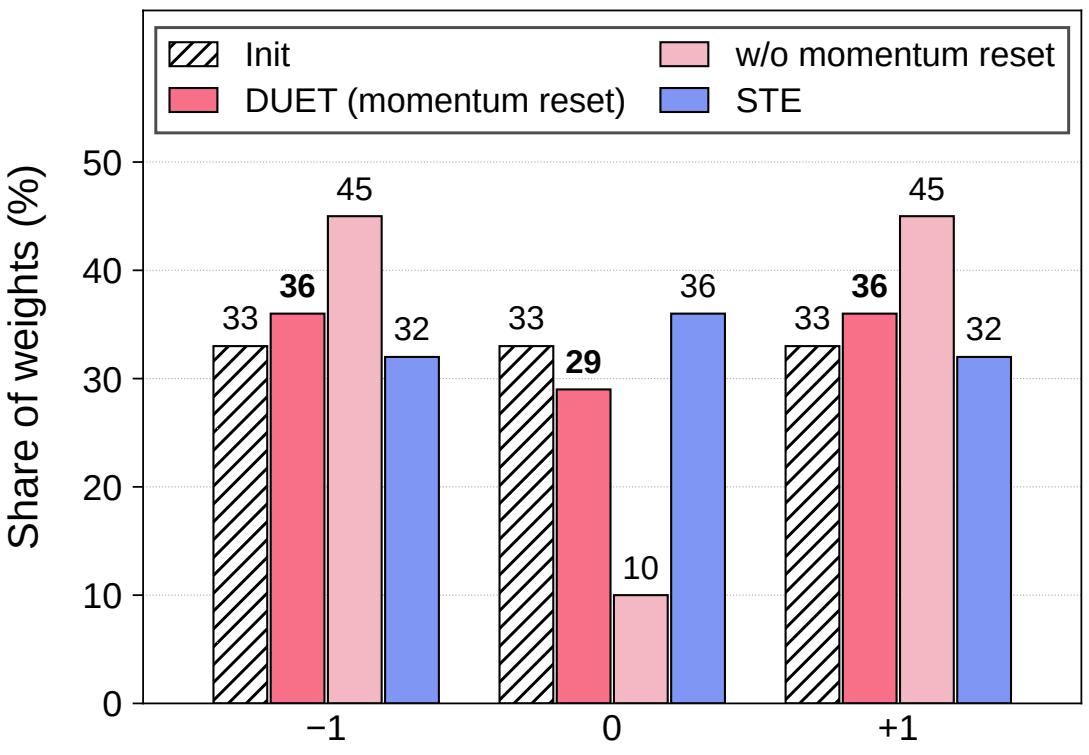}
\end{subfigure}
\caption{\textbf{Discrete update dynamics during ternary pretraining.}
On the 30M-parameter model, (a) shows cumulative transition counts for \ours{}, ECO, DQT, and STE over the first 11,400 steps, normalized by the 30,474,240 quantized linear-layer weights.
(b) shows initial and final ternary weight distributions for \ours{} with and without momentum reset and STE.}
\label{fig:update-dynamics}
\end{figure}

\subsection{Weight Transitions and Distributions}
\label{sec:additional-analysis}

\noindent\textbf{Weight transitions.}
\Cref{fig:flip-rate} compares cumulative weight transitions over the first 11,400 training steps of the 30M-parameter ternary model.
We count weights whose ternary codes change at each step, sum these counts over training, and divide by the total number of quantized linear-layer weights (30,474,240).
\ours{} makes 2.5 transitions per weight, compared with 43.1 for STE, 138.0 for ECO, and 36.7 for DQT.
This corresponds to approximately $17\times$, $55\times$, and $15\times$ fewer transitions than STE, ECO, and DQT, respectively.
SR samples each coordinate independently, whereas \ours{} prioritizes weights with larger target update magnitudes.
Despite fewer transitions, \ours{} achieves lower validation loss than the baselines (\Cref{tab:pretraining-scaling}), suggesting more effective optimization.

\noindent\textbf{Ternary weight distribution.}
\Cref{fig:code-distribution} shows how momentum reset affects the final ternary weight distribution.
Starting from an approximately uniform distribution, \ours{} ends training with 29\% of the weights at zero, compared with 10\% without momentum reset.
Enabling momentum reset also reduces validation loss from 3.6191 to 3.5176 (\Cref{tab:transition-ablation}).
These results indicate that resetting the first moment prevents accumulated gradients from repeatedly moving a weight in the same direction after a transition.

\begin{table*}[!htbp]
  \centering
  \small
  \caption{\textbf{Training memory per GPU on four H200 GPUs (GiB).}
  We report memory usage per GPU, where MW denotes full-precision master weights. Gradient 0.0 indicates that no separate full weight-gradient buffer is used, while $\sim$ marks estimates for configurations exceeding GPU capacity.
  }
  \label{tab:memory-breakdown-4gpu}
  \setlength{\tabcolsep}{4pt}
  \renewcommand{\arraystretch}{1.12}
  \begin{tabularx}{\linewidth}{@{}>{\raggedright\arraybackslash}X l c*{6}{r}@{}}
    \toprule
    \textbf{Model} & \textbf{Method} & \textbf{MW} & \textbf{Weight} & \textbf{Optimizer} & \textbf{Gradient} & \textbf{Activation} & \textbf{Other} & \textbf{Total} \\
    \midrule
    \multirow{3}{*}{\textbf{Qwen3-8B}} & STE & \textcolor{green!50!black}{$\checkmark$} & 7.1 & 13.0 & 6.5 & 3.8 & 5.6 & 36.0 \\
    & ECO & \textcolor{red}{$\times$} & 1.0 & 13.0 & 6.5 & 3.8 & 3.5 & 27.8 \\
    \rowcolor{duetrow}
    \cellcolor{white} & \textbf{\ours{}} & \textcolor{red}{$\times$} & \textbf{1.0} & \textbf{1.8} & \textbf{0.0} & 3.8 & 4.5 & \textbf{11.1} \\
    \cmidrule(lr){1-9}
    \multirow{3}{*}{\textbf{Qwen3-14B}} & STE & \textcolor{green!50!black}{$\checkmark$} & 13.1 & 24.8 & 12.4 & 5.0 & 7.3 & 62.6 \\
    & ECO & \textcolor{red}{$\times$} & 1.5 & 24.8 & 12.4 & 5.0 & 4.1 & 47.8 \\
    \rowcolor{duetrow}
    \cellcolor{white} & \textbf{\ours{}} & \textcolor{red}{$\times$} & \textbf{1.5} & \textbf{3.4} & \textbf{0.0} & 5.0 & 6.2 & \textbf{16.1} \\
    \cmidrule(lr){1-9}
    \multirow{3}{*}{\textbf{Qwen3-30B-A3B}} & STE & \textcolor{green!50!black}{$\checkmark$} & 28.4 & 56.2 & 28.1 & 2.3 & 4.7 & 119.7 \\
    & ECO & \textcolor{red}{$\times$} & 1.9 & 56.2 & 28.1 & 2.3 & 6.7 & 95.2 \\
    \rowcolor{duetrow}
    \cellcolor{white} & \textbf{\ours{}} & \textcolor{red}{$\times$} & \textbf{1.9} & \textbf{7.7} & \textbf{0.0} & 2.3 & 11.5 & \textbf{23.4} \\
    \cmidrule(lr){1-9}
    \multirow{3}{*}{\textbf{Qwen3-32B}} & STE & \textcolor{green!50!black}{$\checkmark$} & 30.0 & 58.6 & 29.3 & 7.3 & 11.5 & 136.7 \\
    & ECO & \textcolor{red}{$\times$} & 2.4 & 58.6 & 29.3 & 7.3 & 7.6 & 105.2 \\
    \rowcolor{duetrow}
    \cellcolor{white} & \textbf{\ours{}} & \textcolor{red}{$\times$} & \textbf{2.4} & \textbf{8.0} & \textbf{0.0} & 7.3 & 8.3 & \textbf{26.0} \\
    \cmidrule(lr){1-9}
    \multirow{3}{*}{\textbf{Qwen3-235B-A22B}} & STE & \textcolor{green!50!black}{$\checkmark$} & 218.5 & 435.9 & 217.9 & 7.7 & $\sim$28 & $\sim$908 \\
    & ECO & \textcolor{red}{$\times$} & 13.2 & 435.9 & 217.9 & 7.7 & $\sim$28 & $\sim$703 \\
    \rowcolor{duetrow}
    \cellcolor{white} & \textbf{\ours{}} & \textcolor{red}{$\times$} & \textbf{13.2} & \textbf{59.5} & \textbf{0.0} & 7.4 & 22.8 & \textbf{102.9} \\
    \bottomrule
  \end{tabularx}
\end{table*}

\subsection{Memory and Training Efficiency}
\label{app:accuracy-memory}

\noindent\textbf{Memory breakdown.}
We investigate how much GPU memory each component consumes during fine-tuning, including weights, optimizer states, gradients, activations, and other allocations.
All measurements use the fine-tuning setup of the experiments reported in \Cref{tab:qwen3-adaptation,tab:qwen3-235b}, with a global batch size of 128, a sequence length of 256, activation checkpointing, and four H200 GPUs.
\Cref{tab:memory-breakdown-4gpu} shows that \ours{} uses the least memory across all five model sizes.
On Qwen3-32B, optimizer-state memory decreases from 58.6 to 8.0~GiB per GPU, while direct gradient accumulation removes a separate 29.3~GiB gradient buffer.
These memory savings allow Qwen3-235B-A22B to fit on four H200 GPUs using 102.9~GiB per GPU.
In contrast, STE is estimated to require $\sim$908~GiB per GPU, compared with $\sim$703~GiB for ECO.

\begin{table*}[!htbp]
\centering
\caption{\textbf{Qwen3 fine-tuning time on four H200 GPUs.}
We report one-epoch training times in hours (h) and minutes (min) for the fine-tuning experiments in \Cref{tab:qwen3-adaptation,tab:qwen3-235b}.
\ours{} achieves training times comparable to those of STE while remaining faster than ECO across models that fit in memory.}
\label{tab:training-efficiency}
\begingroup
\small
\setlength{\tabcolsep}{10pt}
\renewcommand{\arraystretch}{1.2}
\begin{tabularx}{\linewidth}{@{}
  >{\hsize=1.30\hsize\raggedright\arraybackslash}X
  >{\hsize=.90\hsize\centering\arraybackslash}X
  >{\hsize=.90\hsize\centering\arraybackslash}X
  >{\hsize=.90\hsize\columncolor{duetrow!45}[\tabcolsep][0pt]\centering\arraybackslash}X@{}}
\toprule[0.9pt]
\textbf{Model}
& \makecell[c]{\textbf{STE}}
& \makecell[c]{\textbf{ECO}}
& \cellcolor{duetrow}\makecell[c]{\textbf{\ours{}}} \\
\midrule[0.5pt]
Qwen3-8B & 28\,min & 33\,min & 31\,min \\
Qwen3-14B & 47\,min & 54\,min & 50\,min \\
Qwen3-32B & 1\,h\,42\,min & 1\,h\,58\,min & 1\,h\,48\,min \\
\midrule[0.3pt]
Qwen3-30B-A3B & 1\,h\,04\,min & 1\,h\,14\,min & 1\,h\,05\,min \\
Qwen3-235B-A22B & \textcolor{black!55}{\textit{OOM}} & \textcolor{black!55}{\textit{OOM}} & \textbf{4\,h\,43\,min} \\
\bottomrule[0.9pt]
\end{tabularx}
\endgroup
\end{table*}

\noindent\textbf{Training budget.}
We evaluate whether \ours{} maintains training speed while reducing memory usage.
\Cref{tab:training-efficiency} compares one-epoch training times on four H200 GPUs, using FP32 optimizer states for STE and ECO and compressed states for \ours{}. 
On Qwen3-32B, one epoch takes 108\,min with \ours{}, compared with 102\,min for STE and 118\,min for ECO. 
On Qwen3-30B-A3B, \ours{} takes 65\,min, compared with 64\,min for STE and 74\,min for ECO. 
\ours{} also completes one epoch on Qwen3-235B-A22B in 4\,h\,43\,min, while both FP32 baselines exceed the available GPU memory. 
Across the four models that fit all compared configurations, \ours{} takes only 1 to 6\,min longer than STE and is faster than ECO.

\begin{table*}[htbp]
\centering
\caption{\textbf{Effect of master weights and optimizer-state compression on GPU memory.}
All configurations use ZeRO-3 distributed fine-tuning across four H200 GPUs.
Comp. denotes optimizer-state compression with gradient accumulation; $\sim$ marks estimates for configurations that exceed device capacity.}
\label{tab:memory-master-optimizer}
\begingroup
\small
\setlength{\tabcolsep}{6pt}
\renewcommand{\arraystretch}{1.2}
\begin{adjustbox}{max width=\linewidth}
\begin{tabular}{lcrrrrr}
\toprule
& & \multicolumn{5}{c}{\textbf{Peak memory per GPU (GiB)} $\downarrow$} \\
\cmidrule(lr){3-7}
& & \multicolumn{3}{c}{\textbf{Dense}} & \multicolumn{2}{c}{\textbf{MoE}} \\
\cmidrule(lr){3-5}\cmidrule(lr){6-7}
\textbf{Configuration} & \textbf{Comp.} & \textbf{8B} & \textbf{14B} & \textbf{32B} & \textbf{30B-A3B} & \textbf{235B-A22B} \\
\midrule
\multirow{2}{*}{\textit{w/ master weights}} & $\times$ & 36.0 & 62.6 & 136.7 & 119.7 & $\sim$908 \\
& $\checkmark$ & 19.4 & 30.7 & 57.4 & 48.7 & $\sim$308 \\
\midrule
& $\times$ & 27.8 & 47.8 & 105.2 & 95.2 & $\sim$703 \\
\rowcolor{duetrow}
\cellcolor{white}\multirow{-2}{*}{\textit{w/o master weights}} & $\checkmark$
& \textbf{11.1} & \textbf{16.1} & \textbf{26.0} & \textbf{23.4} & \textbf{102.9} \\
\bottomrule
\end{tabular}
\end{adjustbox}
\endgroup
\end{table*}

\begin{samepage}
\noindent\textbf{Peak memory.}
We compare peak GPU memory usage during distributed fine-tuning with ZeRO-3 on four H200 GPUs.
We use the fine-tuning setup in \Cref{tab:training-settings}, with a sequence length of 256, a global batch size of 128, and activation checkpointing.
\Cref{tab:memory-master-optimizer} reports the peak memory per GPU in \Cref{fig:acc-vs-mem}, with estimates for configurations exceeding GPU capacity.
The same compression scheme reduces ECO's memory through MXINT8 first moments, factored second moments, and direct gradient accumulation.
\par
\end{samepage}

\section{Proofs}
\label{app:proofs}
We analyze a single update with the current weights, scales, minibatch, optimizer state, and continuous update fixed.
All expectations are taken over the random decisions made during transition selection.

\noindent\textbf{Notation.}
Let $\hat W\in\mathbb R^n$ collect eligible weights, with continuous update $\Delta W$, discrete update $\Delta\hat W$, and rounding error $\epsilon=\Delta\hat W-\Delta W$.
For transition indicators $I_i\in\{0,1\}$, define selection probabilities $p_i^{\mathrm{DUET}}=\mathbb E_{\mathrm{DUET}}[I_i]$ and $p_i^{\mathrm{SR}}=\mathbb E_{\mathrm{SR}}[I_i]$. All other model weights are held fixed.

\begin{assumption}[Adjacent transitions]
\label[assumption]{ass:adjacent-transitions}
The eligible weights share a fixed grid spacing $\delta>0$ and permit an unclipped transition to an adjacent quantization level in the target update direction:
\begin{equation}
    0<|\Delta w_i|\leq\delta,\qquad
    \Delta\hat w_i=\delta\operatorname{sign}(\Delta w_i)I_i,\qquad i=1,\ldots,n.
    \label{eq:app-adjacent-transitions}
\end{equation}
Coordinates with $\Delta w_i=0$ have $\Delta\hat w_i=0$ and are omitted.
\end{assumption}

\begin{assumption}[Independent stochastic rounding]
\label[assumption]{ass:independent-sr}
For SR, the indicators $I_i$ are independent, with
\begin{equation}
    I_i\sim\operatorname{Bernoulli}(p_i^{\mathrm{SR}}),\qquad p_i^{\mathrm{SR}}=\frac{|\Delta w_i|}{\delta}.
    \label{eq:app-independent-sr}
\end{equation}
\end{assumption}

\noindent
In \ours{}, matching the target update magnitude in expectation gives the transition budget $K=\|\Delta W\|_1/\delta\in[0,n]$.
Both $p^{\mathrm{DUET}}$ and $p^{\mathrm{SR}}$ lie in $\mathcal P:=\{p\in[0,1]^n:\sum_{i=1}^{n}p_i=K\}$.

\begin{assumption}[Second-order Taylor approximation]
\label[assumption]{ass:local-taylor}
We use second-order Taylor approximations of the twice continuously differentiable loss $\mathcal L$, with $H$ evaluated at each expansion point.
In Section~\ref{app:sr-expected-loss}, we expand around $\hat W+\Delta W$ and assume $H_{ii}\geq0$.
In Section~\ref{app:duet-loss-comparison}, we expand around $\hat W$ and assume
\begin{equation}
    H=\nabla^2\mathcal L(\hat W)=h\mathbf I_n,\qquad h\geq0,\qquad
    g=\nabla\mathcal L(\hat W),\qquad \Delta W=-\eta g,\qquad \eta>0,\qquad
    K=\frac{\|\Delta W\|_1}{\delta},
    \label{eq:app-loss-assumptions}
\end{equation}
where $\mathbf I_n$ is the identity matrix.
The expansion points differ because the first isolates SR's rounding error relative to the target update, while the second compares SR and \ours{} from the same starting weights.
\end{assumption}

\subsection{Expected Squared Error of SR}
\label{app:sr-variance}

\begin{lemma}[Expected Squared Error of SR]
\label[lemma]{lem:sr-variance}
Suppose \Cref{ass:adjacent-transitions,ass:independent-sr} hold. Each SR update satisfies
\begin{equation}
    \mathbb E_{\mathrm{SR}}[\Delta\hat w_i]=\Delta w_i,
    \qquad
    \operatorname{Var}_{\mathrm{SR}}(\Delta\hat w_i)
    =\delta|\Delta w_i|-(\Delta w_i)^2.
    \label{eq:sr_variance}
\end{equation}
Since $\hat w_i$ is fixed, $\operatorname{Var}_{\mathrm{SR}}(\hat w_i+\Delta\hat w_i)=\operatorname{Var}_{\mathrm{SR}}(\Delta\hat w_i)$ is also the variance of the updated weight.
\end{lemma}

\begin{proof}
Let $p_i^{\mathrm{SR}}=|\Delta w_i|/\delta$.
SR samples $I_i\sim\operatorname{Bernoulli}(p_i^{\mathrm{SR}})$ and sets $\Delta\hat w_i=\delta\operatorname{sign}(\Delta w_i)I_i$.
Its expectation and variance under this independent Bernoulli sampling rule are given by
\begin{equation}
    \mathbb E_{\mathrm{SR}}[\Delta\hat w_i]
    =\delta\operatorname{sign}(\Delta w_i)p_i^{\mathrm{SR}}=\Delta w_i,
    \qquad
    \operatorname{Var}_{\mathrm{SR}}(\Delta\hat w_i)
    =\delta^2p_i^{\mathrm{SR}}(1-p_i^{\mathrm{SR}})=\delta|\Delta w_i|-(\Delta w_i)^2.
\end{equation}
Since $\mathbb E_{\mathrm{SR}}[\Delta\hat w_i]=\Delta w_i$, the expected squared error satisfies
\begin{equation}
    \mathbb E_{\mathrm{SR}}\!\left[(\Delta\hat w_i-\Delta w_i)^2\right]
    =\mathbb E_{\mathrm{SR}}\!\left[(\Delta\hat w_i-\mathbb E_{\mathrm{SR}}[\Delta\hat w_i])^2\right]
    =\operatorname{Var}_{\mathrm{SR}}(\Delta\hat w_i)
    =\delta|\Delta w_i|-(\Delta w_i)^2.
    \label{eq:sr-squared-rounding-error}
\end{equation}
Summing over the eligible coordinates gives \Cref{eq:sr-variance}.
\end{proof}

\subsection{Expected Loss Gap of SR}
\label{app:sr-expected-loss}

\begin{lemma}[Expected Loss Gap of SR]
\label[lemma]{lem:sr-expected-loss}
Suppose \Cref{ass:adjacent-transitions,ass:independent-sr,ass:local-taylor} hold. The second-order Taylor approximation gives
\begin{equation}
    \mathbb E_{\mathrm{SR}}[\mathcal L(\hat W+\Delta\hat W)]-\mathcal L(\hat W+\Delta W) \mathrel{\approx}\frac12\sum_{i=1}^{n}H_{ii}|\Delta w_i|(\delta-|\Delta w_i|)\geq0.
    \label{eq:sr-loss-continuous-comparison}
\end{equation}
\end{lemma}

\begin{proof}
By \Cref{lem:sr-variance} and independence, $\mathbb E_{\mathrm{SR}}[\epsilon_i\epsilon_j]=0$ for $i\ne j$, and each coordinate satisfies
\begin{equation}
    \mathbb E_{\mathrm{SR}}[\epsilon_i]=0,\qquad
    \mathbb E_{\mathrm{SR}}[\epsilon_i^2]=\operatorname{Var}_{\mathrm{SR}}(\Delta\hat w_i)=|\Delta w_i|(\delta-|\Delta w_i|).
    \label{eq:sr-loss-second-moment}
\end{equation}
The second-order Taylor approximation gives
\begin{equation}
    \mathcal L(\hat W+\Delta\hat W) \mathrel{\approx} \mathcal L(\hat W+\Delta W)+\nabla\mathcal L(\hat W+\Delta W)^\top\epsilon+\frac12\epsilon^\top H\epsilon.
    \label{eq:sr-loss-taylor}
\end{equation}
Taking expectations and using \Cref{eq:sr-loss-second-moment},
\begin{equation}
    \mathbb E_{\mathrm{SR}}[\mathcal L(\hat W+\Delta\hat W)]-\mathcal L(\hat W+\Delta W) \mathrel{\approx} \frac12\sum_{i=1}^{n}H_{ii}\operatorname{Var}_{\mathrm{SR}}(\Delta\hat w_i),
    \label{eq:sr-loss-expected-taylor}
\end{equation}
which gives \Cref{eq:sr-loss-continuous-comparison}.
Since $H_{ii}\geq0$,
\begin{equation}
    \mathbb E_{\mathrm{SR}}[\mathcal L(\hat W+\Delta\hat W)]-\mathcal L(\hat W+\Delta W) \mathrel{\approx} \frac12\sum_{i=1}^{n}H_{ii}|\Delta w_i|(\delta-|\Delta w_i|)\geq0.
    \label{eq:sr-loss-cancellation}
\end{equation}
In this approximation, SR raises expected loss if its variance penalty exceeds $\mathcal L(\hat W)-\mathcal L(\hat W+\Delta W)$.
\end{proof}

\subsection{Expected Squared Error of \ours{}}
\label{app:update-error-derivation}

\begin{lemma}[Expected Squared Error of \ours{}]
\label[lemma]{lem:expected-squared-rounding-error}
Suppose \Cref{ass:adjacent-transitions} holds. Then \ours{} satisfies
\begin{equation}
    \mathbb E_{\mathrm{DUET}}\|\Delta\hat W-\Delta W\|_2^2
    =\delta^2K+\|\Delta W\|_2^2-2\delta\sum_{i=1}^{n}|\Delta w_i|p_i^{\mathrm{DUET}}.
    \label{eq:app-update-error-expansion}
\end{equation}
\end{lemma}

\begin{proof}
Since $I_i^2=I_i$, $\Delta w_i\ne0$, and $\mathbb E_{\mathrm{DUET}}[I_i]=p_i^{\mathrm{DUET}}$,
\begin{equation}
    \mathbb E_{\mathrm{DUET}}[(\Delta\hat w_i-\Delta w_i)^2]
    =\mathbb E_{\mathrm{DUET}}\!\left[\delta^2I_i-2\delta|\Delta w_i|I_i+(\Delta w_i)^2\right]
    =\delta^2p_i^{\mathrm{DUET}}-2\delta|\Delta w_i|p_i^{\mathrm{DUET}}+(\Delta w_i)^2.
    \label{eq:app-coordinate-rounding-error}
\end{equation}
Summing over coordinates gives
\begin{equation}
    \mathbb E_{\mathrm{DUET}}\|\Delta\hat W-\Delta W\|_2^2
    =\sum_{i=1}^{n}\mathbb E_{\mathrm{DUET}}[(\Delta\hat w_i-\Delta w_i)^2]
    =\delta^2\sum_{i=1}^{n}p_i^{\mathrm{DUET}}+\|\Delta W\|_2^2-2\delta\sum_{i=1}^{n}|\Delta w_i|p_i^{\mathrm{DUET}}.
    \label{eq:app-summed-rounding-error}
\end{equation}
Substituting $\sum_i p_i^{\mathrm{DUET}}=K$ gives \Cref{eq:app-update-error-expansion}.
\end{proof}

\subsection{Expected Squared Error Comparison with SR}
\label{app:duet-error-comparison}

\begin{lemma}[Expected Squared Error Comparison with SR]
\label[lemma]{lem:duet-error-comparison}
Suppose \Cref{ass:adjacent-transitions,ass:independent-sr} hold.
For the same current weights, target continuous update, and grid spacing, \ours{} satisfies
\begin{equation}
    \mathbb E_{\mathrm{DUET}}\|\Delta\hat W-\Delta W\|_2^2
    \leq\mathbb E_{\mathrm{SR}}\|\Delta\hat W-\Delta W\|_2^2.
\end{equation}
\end{lemma}

\begin{proof}
Order the weights so that $|\Delta w_1|\geq\cdots\geq|\Delta w_n|$, breaking ties in a fixed order.
For $0<K<n$, \Cref{eq:duet-transition-count} gives the probability of selecting weight $i$:
\begin{equation}
    k=\lfloor K\rfloor,\qquad \rho=K-k,\qquad
    p_i^{\mathrm{DUET}}=\begin{cases}
        1, & i\leq k,\\
        \rho, & i=k+1,\\
        0, & i>k+1,
    \end{cases}
    \qquad \sum_{i=1}^{n}p_i^{\mathrm{DUET}}=K.
    \label{eq:app-loss-topk-marginals}
\end{equation}
The SR probabilities satisfy $0\leq p_i^{\mathrm{SR}}\leq1$ and $\sum_{i=1}^{n}p_i^{\mathrm{SR}}=K$.
For $i>k$, $|\Delta w_i|\leq|\Delta w_{k+1}|$ and $p_i^{\mathrm{SR}}\geq0$, so
\begin{equation}
    \sum_{i=1}^{n}|\Delta w_i|p_i^{\mathrm{SR}}
    \leq\sum_{i=1}^{k}|\Delta w_i|p_i^{\mathrm{SR}}
    +|\Delta w_{k+1}|\left(K-\sum_{i=1}^{k}p_i^{\mathrm{SR}}\right)
    =|\Delta w_{k+1}|K
    +\sum_{i=1}^{k}\bigl(|\Delta w_i|-|\Delta w_{k+1}|\bigr)p_i^{\mathrm{SR}}.
    \label{eq:app-loss-topk-tail-bound}
\end{equation}
For $i\leq k$, $|\Delta w_i|-|\Delta w_{k+1}|\geq0$.
Using $p_i^{\mathrm{SR}}\leq1$ and $K=k+\rho$ gives
\begin{equation}
    |\Delta w_{k+1}|K
    +\sum_{i=1}^{k}\bigl(|\Delta w_i|-|\Delta w_{k+1}|\bigr)p_i^{\mathrm{SR}}
    \leq|\Delta w_{k+1}|K
    +\sum_{i=1}^{k}\bigl(|\Delta w_i|-|\Delta w_{k+1}|\bigr)
    =\sum_{i=1}^{k}|\Delta w_i|+\rho|\Delta w_{k+1}|.
    \label{eq:app-loss-topk-head-bound}
\end{equation}
Combining \Cref{eq:app-loss-topk-tail-bound,eq:app-loss-topk-head-bound} with \Cref{eq:app-loss-topk-marginals} gives
\begin{equation}
    \sum_{i=1}^{n}|\Delta w_i|p_i^{\mathrm{SR}}
    \leq\sum_{i=1}^{k}|\Delta w_i|+\rho|\Delta w_{k+1}|
    =\sum_{i=1}^{n}|\Delta w_i|p_i^{\mathrm{DUET}}.
    \label{eq:app-loss-topk-ordering}
\end{equation}
For $K=0$ or $n$, the feasible allocation is unique, so equality holds.

\noindent
Since $K=\|\Delta W\|_1/\delta$ and $p_i^{\mathrm{SR}}=|\Delta w_i|/\delta$, we have
\begin{equation*}
    \delta^2K=\delta\|\Delta W\|_1,
    \qquad
    \delta\sum_{i=1}^{n}|\Delta w_i|p_i^{\mathrm{SR}}
    =\sum_{i=1}^{n}|\Delta w_i|^2=\|\Delta W\|_2^2.
\end{equation*}
Subtracting \Cref{eq:sr-variance} from \Cref{eq:app-update-error-expansion} therefore yields
\begin{equation}
    \mathbb E_{\mathrm{DUET}}\|\Delta\hat W-\Delta W\|_2^2
    -\mathbb E_{\mathrm{SR}}\|\Delta\hat W-\Delta W\|_2^2
    =-2\delta\sum_{i=1}^{n}|\Delta w_i|(p_i^{\mathrm{DUET}}-p_i^{\mathrm{SR}})\leq0.
    \label{eq:app-loss-error-comparison}
\end{equation}
Thus, \ours{} achieves no greater expected squared error than SR.
\end{proof}

\subsection{Expected Loss Comparison with SR}
\label{app:duet-loss-comparison}

\begin{lemma}[Expected Loss Comparison with SR]
\label[lemma]{lem:duet-loss-comparison}
Suppose \Cref{ass:adjacent-transitions,ass:independent-sr,ass:local-taylor} hold, including \Cref{eq:app-loss-assumptions}.
For this comparison, $\mathcal L$ denotes the second-order Taylor approximation of the loss around $\hat W$.
For the same current weights and target continuous update, \ours{} satisfies
\begin{equation}
    \mathbb E_{\mathrm{DUET}}[\mathcal L(\hat W+\Delta\hat W)]\leq\mathbb E_{\mathrm{SR}}[\mathcal L(\hat W+\Delta\hat W)].
\end{equation}
The expected loss difference equals the corresponding difference in expected squared error divided by $2\eta$, as in \Cref{eq:app-loss-final-comparison}.
\end{lemma}

\begin{proof}
\noindent\textbf{(i) Expected loss under the magnitude constraint.}
For any selection rule with marginal probabilities $p\in\mathcal P$, $I_i^2=I_i$ and $\sum_i p_i=K$ give
\begin{equation}
    \mathbb E\|\Delta\hat W\|_2^2
    =\delta^2\sum_{i=1}^{n}\mathbb E[I_i]
    =\delta^2K.
    \label{eq:app-loss-second-moment}
\end{equation}
By the definition of $\mathcal L$ and $H=h\mathbf I_n$,
\begin{equation}
    \mathbb E[\mathcal L(\hat W+\Delta\hat W)]
    \mathrel{=}\mathcal L(\hat W)+g^\top\mathbb E[\Delta\hat W]+\frac{h\delta^2}{2}K.
    \label{eq:app-loss-quadratic-expansions}
\end{equation}
Using $g=-\Delta W/\eta$ and $\mathbb E[\Delta\hat w_i]=\delta\operatorname{sign}(\Delta w_i)p_i$,
\begin{equation}
    \mathbb E[\mathcal L(\hat W+\Delta\hat W)]
    \mathrel{=}\mathcal L(\hat W)-\frac{\delta}{\eta}\sum_{i=1}^{n}|\Delta w_i|p_i+\frac{h\delta^2}{2}K.
    \label{eq:duet-loss-quadratic-expansion}
\end{equation}
Only the weighted sum $\sum_i|\Delta w_i|p_i$ depends on the allocation.

\noindent\textbf{(ii) Comparison with SR.}
Since $\mathbb E_{\mathrm{SR}}\|\Delta\hat W\|_2^2=\delta\|\Delta W\|_1=\delta^2K$, the second-order terms cancel in \Cref{eq:duet-loss-quadratic-expansion}, giving
\[
    \mathbb E_{\mathrm{DUET}}[\mathcal L(\hat W+\Delta\hat W)]
    -\mathbb E_{\mathrm{SR}}[\mathcal L(\hat W+\Delta\hat W)]
    \mathrel{=}-\frac{\delta}{\eta}\sum_{i=1}^{n}|\Delta w_i|(p_i^{\mathrm{DUET}}-p_i^{\mathrm{SR}}).
\]
Combining this identity with \Cref{eq:app-loss-error-comparison} gives
\begin{equation}
    \mathbb E_{\mathrm{DUET}}[\mathcal L(\hat W+\Delta\hat W)]
    -\mathbb E_{\mathrm{SR}}[\mathcal L(\hat W+\Delta\hat W)]
    \mathrel{=}\frac{\mathbb E_{\mathrm{DUET}}\|\Delta\hat W-\Delta W\|_2^2
    -\mathbb E_{\mathrm{SR}}\|\Delta\hat W-\Delta W\|_2^2}{2\eta}\leq0.
    \label{eq:app-loss-final-comparison}
\end{equation}
Thus, \ours{} achieves no greater expected loss than SR under the stated second-order approximation.
\end{proof}

\end{document}